\documentclass[letterpaper]{article}
\usepackage{natbib}
\usepackage{preprint-layout,times}
\usepackage{amsmath,amssymb,mathtools}

\usepackage{graphicx,booktabs,longtable,multirow,array}
\usepackage{placeins,needspace,float}
\setcitestyle{authoryear,round,citesep={;},aysep={,},yysep={;}}
\usepackage[hidelinks]{hyperref}
\usepackage{url}
\hypersetup{
  pdftitle={One Token Flips the Verdict: Hypergraph Propagation and State Readout Dissociate in Selective Belief Revision},
  pdfauthor={Yilin Huang, Yining Sun, Hongming Tan, Wai Kin Victor Chan},
  pdflang={en}
}
\newcommand{\None}{\textsc{NoGraph}}
\newcommand{\True}{\textsc{True}}
\newcommand{\Static}{\textsc{StaticSource}}

\title{One Token Flips the Verdict:\\Hypergraph Propagation and State Readout\\Dissociate in Selective Belief Revision}
\author{%
  \textbf{\href{https://openreview.net/profile?id=~Yilin_Huang4}{Yilin Huang}}\textsuperscript{1,*}\quad
  \textbf{\href{https://openreview.net/profile?id=~Yining_Sun11}{Yining Sun}}\textsuperscript{1}\quad
  \textbf{\href{https://openreview.net/profile?id=~Hongming_Tan1}{Hongming Tan}}\textsuperscript{1}\quad
  \textbf{\href{https://openreview.net/profile?id=~Wai_Kin_Victor_Chan1}{Wai Kin Victor Chan}}\textsuperscript{1}\\[3pt]
  \textsuperscript{1}Tsinghua University, China\\[2pt]
  \textsuperscript{*}Corresponding author: \href{mailto:huangyl25@mails.tsinghua.edu.cn}{\nolinkurl{huangyl25@mails.tsinghua.edu.cn}}}
\date{}

\begin{document}
\maketitle
\begin{abstract}
Selective belief revision requires propagating evidence changes while preserving judgments whose justification remains unchanged. We identify a propagation–readout dissociation in two 8B language models, where beneficial evidence propagation coexists with context-sensitive joint judgments. We introduce Evidence–Intervention–Claim (EIC) to study this dissociation by intervening on evidence and resolving each claim's supporting and opposing coverage before and after the change. Updating intermediate hypergraph sources improves multihop revision over matched StaticSource training by 9.01 points on FLDx2-formal and 34.34 on EntailmentBank across three Qwen seeds. Yet pairing a graph-recoverable partial endpoint with itself reduces Qwen's joint accuracy from 94.94\% to 11.24\%, despite unchanged endpoint evidence and a bitwise-identical graph residual. Changing only the preceding state token from partial to full raises conditional second-state partial accuracy from 12.92\% to 82.58\%. Crossed interventions separate token, companion-evidence, and generated-history effects; a pre-specified prospective source-disjoint replication supports the same pattern. Frozen probes reveal decodable correct-state information on failed endpoints, and source-trajectory interventions demonstrate causal influence on native predictions. The dissociation also persists, though attenuated, when oracle graphs are replaced at inference by cross-fitted predicted graphs in an additional Qwen control. A matched Shared/Masked comparison isolates generated-label visibility while preserving training coverage, paired output grammar, supervision, and main-decoder forward-token budget. On non-identical evidence views missing different necessary premises but warranting partial at both endpoints, Joint accuracy rises from 8.37\% to 59.67\% across three Qwen seeds, at original-task affected/preserved/multihop Joint costs of 2.03/0.10/3.91 points. These findings identify generated-label visibility as a controllable source of judgment errors and quantify the preservation–update trade-off.

\end{abstract}

\section{Introduction}
\label{sec:introduction}
Evidence changes require both revision and preservation. When a study is corrected, a literature assistant may report claim states before and after the change. It can generate these judgments jointly or separately.

Suppose a claim needs two premises and only one remains visible. Its justification is partial, whether paired with a complete view or a copy of itself. Two 8B models judge the first pairing correctly more than nine times in ten and the second fewer than once in eight, despite unchanged endpoint evidence, justification, and target. Partial endpoints occur in the original training set, but partial-preservation pairings do not. Does this unseen composition disrupt evidence propagation or state readout?

\begin{figure}[t]
  \centering
  \includegraphics[width=\linewidth]{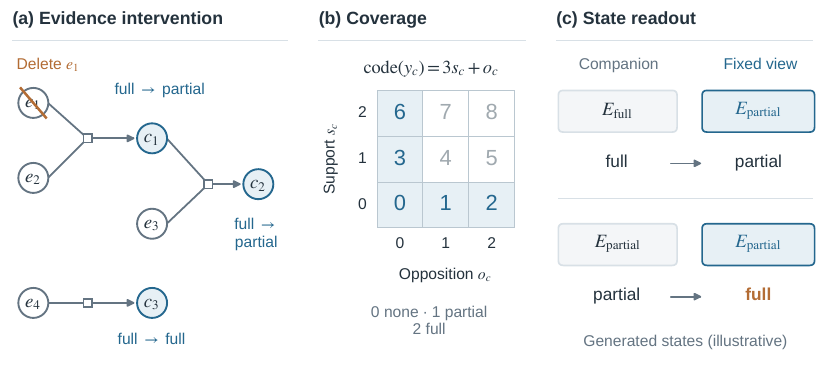}
  \caption{\textbf{Evidence determines the state; generated context can redirect its readout.} (a) Removing $e_1$ changes registered support for $c_1,c_2$ from full to partial while $c_3$ stays full; squares denote registered premise groups. (b) Support and opposition coverage define nine codes; shaded cells are the five states observed in the main corpora. A supplemental synthetic evaluation covers all nine. (c) Re-pairing a partial endpoint changes its second verdict despite fixed evidence, registered justification, and target (illustrative).}
  \label{fig:overview}
\end{figure}

Aggregate accuracy can conceal behavioral failures and shortcuts \citep{ribeiro2020checklist,geirhos2020shortcut}. Evidence--Intervention--Claim (EIC) makes \emph{evidence propagation} and \emph{autoregressive state readout} separately testable: evidence interventions change registered support/opposition coverage, while a hypergraph branch supplies view-local residuals at the vocabulary head. Dynamic source updates improve multihop revision over matched StaticSource training by 9.01 points on FLDx2-formal and 34.34 on EntailmentBank across three Qwen seeds. Yet partial-diagonal pairing drops Joint from 94.94\% to 11.24\% (Qwen) and 91.01\% to 4.49\% (Llama), with a bitwise-identical graph residual.

\Needspace{7\baselineskip}
This coexistence motivates testing the decoder path directly. Crossed interventions separate effects of the preceding state token, companion evidence, and earlier history; matched controls establish label visibility as a controllable source of preservation errors. Our contributions are threefold:

\noindent\textbf{(1) Intervention framework.} EIC specifies evidence-defined targets and independently intervenes on evidence contributions and generated context, enabling causal tests of their distinct roles.

\noindent\textbf{(2) Causal localization.} Generated labels causally redirect judgments at fixed target evidence and graph residual. Matched source updates improve multihop revision, frozen probes decode state information, and trajectory exchanges alter native prediction margins.

\noindent\textbf{(3) Generation design.} Matched label masking raises differing-premise preservation from 8.37\% to 59.67\% across three Qwen seeds without adding the missing composition. Comparisons with factorization, augmentation and consistency rules quantify necessary-update and runtime costs.

\section{Related Work}
\label{sec:related_work}
\paragraph{Belief revision and consequence tracking.}
Classical belief revision formalizes belief change \citep{alchourron1985agm}; truth-maintenance systems track justifications \citep{doyle1979tms,dekleer1986atms}, and Belnap separates supporting from opposing information \citep{belnap1977fourvalued}. Belief-R scores update versus retention \citep{wilie2024beliefr}; BeliefBank and rational-revision studies test consistency under new information \citep{kassner2021beliefbank,hase2023beliefs,hase2024rational}. Model editors make targeted factual changes \citep{decao2021editing,meng2022rome,meng2023memit,mitchell2022mend,mitchell2022serac}, with related work addressing downstream consequences \citep{zhong2023mquake,cohen2024ripple,dong2025chainedit}. EIC changes evidence at fixed inference-time weights, with a matched NoGraph baseline, then varies generation context at fixed warranted states.

\paragraph{Composition and generated context.}
Compositional generalization tests familiar components in novel combinations \citep{lake2018systematicity,keysers2020cfq,kim2020cogs}, including multi-step composition \citep{dziri2023faith} and reversed relations \citep{berglund2024reversal}. Our partial diagonal pairs familiar endpoints in an unseen preservation composition, holding their warranted states fixed. Outputs also shift with prompt format and demonstrations \citep{sclar2024format,zhao2021calibrate,lu2022order,min2022demonstrations}, and generated rationales can be unfaithful \citep{turpin2023unfaithful}. \citet{liu2026readoutshortcut} studies arithmetic answer selection driven by the prefix. \citet{pmlr-v235-bachmann24a} identify shortcuts from teacher-forced training. EIC tests generated-label effects against evidence-defined target states. Crossed controls vary context while fixing target evidence, residual and output position. Matched visibility tests measure preservation and required updates.

\paragraph{Structured representations for evidence-conditioned reasoning.}
Structured architectures such as message passing and hypergraph networks organize relational dependencies among evidence, intermediate claims, and structured reasoning units \citep{gilmer2017mpnn,feng2019hgnn,chien2022allset}, while reasoning-oriented methods model explicit inference structures or intermediate reasoning paths \citep{clark2020reasoners,tafjord2021proofwriter,wei2022cot,wang2023selfconsistency}. Unlike prior structured reasoning approaches that primarily target improved inference, we use structured representations as a controlled interface for studying evidence-conditioned generation. Our hypergraph module keeps propagated residuals separate from autoregressive cache states, allowing evidence-dependent contributions to remain fixed while decoder context changes. Matched source-update controls distinguish intermediate-source propagation from target-side refinement effects. The contribution lies in enabling separate interventions on the graph contribution and autoregressive context within the same model.

\begin{table}[t]
\centering
\caption{Dataset coverage. $A$: affected claims; $P$: preserved claims; $M\subseteq A$: multihop affected claims. Scope cells give claims/source components ($n/s$) on the source-disjoint test set (Section~\ref{sec:experiments}).}
\label{tab:data}
\setlength{\tabcolsep}{4pt}
\begin{tabular}{lrrrrr}
\toprule
Dataset & Train pairs & Test pairs & $A$: $n/s$ & $P$: $n/s$ & $M$: $n/s$ \\
\midrule
EntailmentBank & 2532 & 374 & 221 / 186 & 973 / 186 & 33 / 33 \\
FLDx2-formal & 3209 & 629 & 384 / 249 & 705 / 384 & 135 / 98 \\
SciFact & 240 & 179 & 196 / 179 & 13 / 11 & N/A \\
\bottomrule
\end{tabular}
\end{table}

\section{The EIC Framework}
\label{sec:task}

EIC separates the registered justification structure that defines target states from the view-visible structure supplied for propagation. A belief is a generated judgment of supporting and opposing coverage; it should change exactly when an evidence intervention changes its warranted state (Figure~\ref{fig:overview}).

\subsection{Task and registered dependencies}

An annotated instance is $(x,\mathcal H)$, with text input $x=(E_0,E_1,C,b)$: two evidence views $E_v$ ($v\in\{0,1\}$), an ordered claim set $C$, and an indicator $b\in\{0,1\}$ identifying the before view.
A registered hypergraph $\mathcal H$ defines the justification contract through groups $g=(S_g,t_g,p_g)$, each connecting evidence or claim premises $S_g$ to target claim $t_g$ with polarity $p_g\in\{+,-\}$ for support or opposition.
Write $E^{\mathrm{pre}}=E_b$ and $E^{\mathrm{post}}=E_{1-b}$ for the two temporal endpoints. The target is $(y_c^{\mathrm{pre}},y_c^{\mathrm{post}})=(y_c(E^{\mathrm{pre}};\mathcal H),y_c(E^{\mathrm{post}};\mathcal H))$.
Changing a generated label does not change either evidence-defined target. Both endpoint states are generated; neither a gold prior state nor an affected-claim indicator is supplied. Propagation receives the view-visible graph $\mathcal G_v\subseteq\mathcal H$: only groups with all source identifiers available enter; groups with missing sources are omitted entirely.

We construct these instances from EntailmentBank (EB) \citep{dalvi2021entailmentbank}, FLDx2-formal (FLD) \citep{morishita2023fld,morishita2024fldx2}, and SciFact \citep{wadden2020scifact}.
Registered proofs or rationale sets define the dependencies; evidence deletions receive a temporal direction independently of their labels, yielding both additions and deletions (Appendix~\ref{app:protocol}). Labels retain the scope of $\mathcal H$ when filtering removes groups from $\mathcal G_v$. Visible-graph replay can therefore return none for a partial target, exposing an information limit before learned errors are assessed. Source components connect shared identifiers across versions; training pairs whose component touches test are quarantined.

\subsection{Dual-axis nine-state representation}

A claim state records supporting and opposing coverage independently:
\begin{equation}
 y_c(E;\mathcal H)=(s_c,o_c)\in\{0,1,2\}^2,
 \qquad \operatorname{code}(y)=3s_c+o_c,
 \label{eq:state-code}
\end{equation}
Here $s_c$ and $o_c$ are support and opposition coverage; $0$, $1$, and $2$ denote none, partial, and full.
The nine states retain conflicting coverage: absent support does not imply opposition. Coverage is defined over registered $\mathcal H$, rather than filtered $\mathcal G_v$: a group contributes full when all premises are full, partial when some coverage remains but is incomplete, and none otherwise; each polarity takes the maximum over alternative groups. Evidence is full when present and none when absent; claim premises inherit positive coverage, recomputed to a fixed point. Partial denotes incomplete justification, not confidence. The main corpora instantiate five codes: $\{0,1,2,3,6\}$.

The model outputs one line per claim, \texttt{cXXXX=before,after}, in a single free-running autoregressive completion, so each judgment conditions on the model's own preceding predictions.

\subsection{Evaluation across correctness, behavior, and depth}

Gold endpoint equality partitions claims into affected $A=\{c:y_c^{\mathrm{pre}}\ne y_c^{\mathrm{post}}\}$ and preserved $P=\{c:y_c^{\mathrm{pre}}=y_c^{\mathrm{post}}\}$.
The multihop subset $M\subseteq A$ has registered intervention depth $d\geq2$, the shortest path from intervened evidence through changed claims (alias edges count zero); $d$ is a data annotation, distinct from neural rounds $R$.
For $S\in\{A,P,M\}$, $S$-Joint is the macro-averaged indicator that both predicted endpoints $\hat y_c^{\mathrm{pre}},\hat y_c^{\mathrm{post}}$ match the gold endpoints, averaging claims within pairs, pairs within source components, then components equally (Table~\ref{tab:data} gives the counts).
The behavior axis compares the predicted two-axis change $\hat y_c^{\mathrm{post}}-\hat y_c^{\mathrm{pre}}$ with its gold counterpart. On $A$, A-DeltaMatch is the rate of matching changes, A-NoChange of zero predicted changes, and A-WrongChange of nonzero but incorrect changes. On $P$, P-StayRate is the rate of unchanged predictions and P-SpuriousChange of changed predictions. These rates use the same source-macro averaging; retaining a wrong state earns P-StayRate but not Joint (Table~\ref{tab:behavior-summary}; Appendix~\ref{app:behavior}). Malformed completions invalidate the pair and stay in every denominator.

\section{Controlled Evidence Hypergraph Propagation}
\label{sec:method}
\begin{figure}[t]
  \centering
  \includegraphics[width=\linewidth]{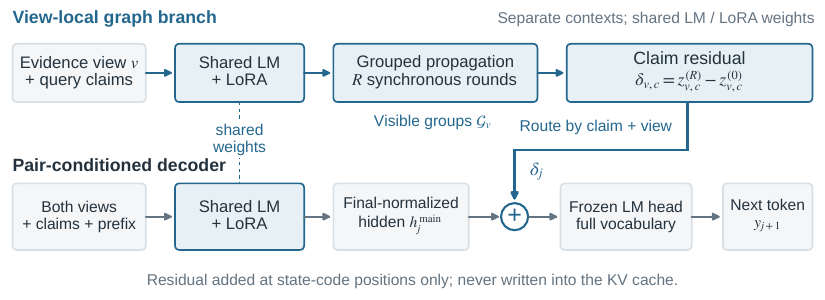}
  \caption{\textbf{Evidence hypergraphs condition state-token readouts.} Shared language-model (LM) weights with low-rank adaptation (LoRA) encode views and the paired prompt separately. View-local propagation supplies claim residuals at the vocabulary head, outside the key--value (KV) cache. LoRA and graph parameters learn by cross-entropy (CE); the base LM and head are frozen. Equation~\eqref{eq:group-message} specifies the claim update.}
  \label{fig:residual-architecture}
\end{figure}

To separate evidence propagation from state readout, our hypergraph branch injects claim-specific residuals derived from view-visible evidence while keeping decoder context independently variable (Figure~\ref{fig:residual-architecture}). This provides a controlled interface for testing the propagation--readout boundary.

\subsection{View-local Evidence Representations}
A shared language model (LM) with low-rank adaptation (LoRA) \citep{hu2022lora} encodes the joint pair and each view in three separate contexts.
Each view lists evidence before claims without serializing graphs; evidence nodes use mean token states and claims use final-token states (Appendix~\ref{app:protocol}).
Propagation receives $\mathcal G_v$; visible groups encode dependencies, not gold states or premise satisfaction.

\subsection{Grouped Evidence Propagation}
Grouped propagation learns dependency-conditioned transformations over visible evidence groups rather than executing symbolic proof rules.
Let $z_s^{(r)}\in\mathbb R^D$ denote node $s$'s $D$-dimensional state at round $r$ (view index omitted). For $r=0,\ldots,R-1$:
\begin{align}
 u_g^{(r)} &= \frac{1}{|S_g|}\sum_{s\in S_g}z_s^{(r)}, \nonumber\\
 m_g^{(r)} &= W_{\uparrow}\!\left[
   \operatorname{GELU}\!\left(W_{\downarrow}[z_{t_g}^{(r)};u_g^{(r)}]\right)
   \odot s_{p_g}\right], \label{eq:group-message}\\
 z_c^{(r+1)} &= z_c^{(r)}+
   \frac{1}{|\mathcal G_c|}\sum_{g\in\mathcal G_c}m_g^{(r)},
 \qquad \mathcal G_c=\{g\in\mathcal G_v:t_g=c\}. \nonumber
\end{align}
Here $W_{\downarrow},W_{\uparrow}$ are learned projections, $s_{p_g}$ is a learned polarity vector, and GELU is the Gaussian error linear unit; $[\,;\,]$ concatenates and $\odot$ multiplies elementwise; empty source pools are zero, and nodes without incoming groups remain fixed. Appendix~\ref{app:protocol} specifies rank-16 projections and polarity vectors. Pooling is not symbolic conjunction or disjunction; all visible groups act from round one without truth-value gates.

\subsection{Claim-aligned Controlled Readout Interface}
After $R$ rounds, each claim obtains a view-local residual representing the accumulated evidence-dependent contribution:
\begin{equation}
 \delta_{v,c}=z_{v,c}^{(R)}-z_{v,c}^{(0)}.
 \label{eq:graph-residual}
\end{equation}
At grammar-routed state-code positions, we add the claim/view residual to the main decoder's final-normalized hidden state, immediately before the model's original vocabulary head:
\begin{equation}
 p_\theta(\cdot\mid x,a_{\leq j})=
 \operatorname{softmax}_{\mathcal V}
 \left(W_{\mathrm{LM}}(h_j^{\mathrm{main}}+\delta_j)\right),
 \label{eq:native-readout}
\end{equation}
Here $a_j$ is completion token $j$, $\theta$ denotes trainable parameters, and $\mathcal V$ is the full vocabulary; $h_j^{\mathrm{main}},\delta_j\in\mathbb R^D$ and $W_{\mathrm{LM}}\in\mathbb R^{|\mathcal V|\times D}$; $\delta_j=\delta_{v,c}$ at routed positions and zero elsewhere (graph dependence omitted for readability).
Head-local injection keeps residuals outside the transformer stream and KV cache, separating propagation from decoding and enabling the exact decomposition $W_{\mathrm{LM}}(h+\delta)=W_{\mathrm{LM}}h+W_{\mathrm{LM}}\delta$ at fixed prefixes. Generated tokens still affect later predictions. Greedy generation predicts both endpoints without gold states (Appendix~\ref{app:protocol}).

\subsection{Propagation Controls}
\textsc{NoGraph} omits the graph branch; \textsc{True}/\textsc{Shuffled} use registered/frozen randomized groups.
\textsc{All-evidence residual}, \textsc{Random}, and \textsc{Similarity} use positively tagged evidence-only pools without claim dependencies; retrieval budgets count unique visible gold evidence ancestors, and similarity uses frozen GTE-Qwen2-1.5B-instruct embeddings.
\textsc{StaticSource} replaces $u_g^{(r)}$ with $|S_g|^{-1}\sum_{s\in S_g}z_s^{(0)}$, retaining evolving targets, topology, polarity, parameters, rounds and gradients. Inference-time source freezing complements matched training. These controls separate structured propagation from added evidence exposure or repeated target refinement.

Label-free visible-graph replay audits information availability (Appendix~\ref{app:symbolic}): EB reaches 96.97\% M-Joint but 8.60\% A-Joint; filtering can hide groups needed for partial coverage.

\section{Experimental Design}
\label{sec:experiments}
We test propagation benefits and contextual causes of judgment errors, then evaluate preservation together with required updates.

\subsection{Models, Training, and Evaluation Scope}
The main experiments evaluate Qwen3-8B-Base \citep{yang2025qwen3} and Llama-3.1-8B \citep{grattafiori2024llama3} on tests sharing neither source components nor normalized evidence--claim endpoints with training. The structure/round matrix and six-epoch CE training were fixed beforehand; all configurations report epoch~6. Seed~42 is used unless marked as three-seed repetitions (42/43/44). FLD has a primary test and three disjoint extensions: A for training/prefix--residual controls, B for readout/source-freezing replication, and C for prospective crossed attribution. Follow-up EB $R=3$/FLD $R=4$ were selected after the initial sweep and fixed before extension evaluation. Main graphs use registered gold dependencies; Section~\ref{sec:results-predicted} tests predicted graphs. Intervals resample sources at fixed checkpoints; SDs measure training-run variation. Appendices~\ref{app:test-provenance}--\ref{app:protocol} detail chronology, statistics, and implementation.

Follow-ups add Qwen3-14B-Base, an NF4 Qwen3-30B-A3B MoE, synthetic nine-state diagnostics, and consumers trained on predicted graphs. N1/N2 are development edits of existing evaluation sources held out from training. Matched masking is evaluated on Qwen.

\subsection{Propagation Evaluation and Source-update Controls}
At $R=2$, the six conditions in Section~\ref{sec:method} retain all visible evidence in the decoder and differ only in the residual branch. \True{} trains separately at $R\in\{2,3,4,5\}$ for each model/dataset. Matched three-seed Qwen \Static{} training freezes source states at $R=3$ (EntailmentBank) and $R=4$ (FLD).

\subsection{Controlled Readout Probes and Endpoint Recombination}
Each endpoint's target depends only on its evidence and registered justification. We recombine the fixed multihop cohort into original, reversed, $(E_0,E_0)$, and $(E_1,E_1)$ pairs, retaining endpoint evidence, graph, and label; matched quartet batches score both positions and Joint. The original training set includes partial endpoints but no partial$\to$partial transitions. FLD has 135 claims/98 sources; partial/full analysis uses 133/97. The \emph{graph-recoverable cohort} retains 121 claims/89 sources whose partial labels match visible-graph replay, independently of neural predictions; twelve excluded labels receive none. This separates graph information limits from learned errors. Fixed-checkpoint probes test exact copying, single-view queries, one-token prefixes, and decoder/residual logits (Appendix~\ref{app:factorization}).

\begingroup
\setlength{\parskip}{4.5pt}
\section{\texorpdfstring{Results: Evidence Contributions and Label-Dependent Judgments}{Results: Evidence Contributions and Label-Dependent Judgments}}
\label{sec:results}

\subsection{Registered dependencies improve selective revision}
\label{sec:results-structure}

At matched $R=2$, the registered hypergraph improves A-Joint/P-Joint over shuffled and all-evidence residuals in all six model--dataset settings, and M-Joint over both retrieval controls in all four multihop settings (Table~\ref{tab:main-structure}). Random-$k$ and Similarity Top-$k$ improve preservation but reduce M-Joint in all eight comparisons. Their 235 unchanged multihop predictions all assign full/full (83 distinct claims/65 sources): high preservation can mask missed changes. The comparison attributes gains to the registered graph package, whose grouping, polarity, and dependencies vary together. \True{} also reduces A-NoChange and P-SpuriousChange relative to \None{} in all six settings (Table~\ref{tab:behavior-summary}), while FLD M-Joint at $R=2$ is below NoGraph.

\begin{table}[t]
\centering
\caption{Main structure comparison with CE on the source-disjoint test set. All residual arms use matched $R=2$; NoGraph uses $R=0$. Values are source-macro Joint accuracy (\%). Bold marks the best unrounded result within each model, dataset, and metric, including ties.}
\label{tab:main-structure}
\setlength{\tabcolsep}{4pt}
\begin{tabular*}{\linewidth}{@{\extracolsep{\fill}}lrrrrrrrr@{}}
\toprule
 & \multicolumn{3}{c}{EntailmentBank} & \multicolumn{3}{c}{FLDx2-formal} & \multicolumn{2}{c}{SciFact} \\
\cmidrule(lr){2-4}\cmidrule(lr){5-7}\cmidrule(l){8-9}
Condition & A & P & M & A & P & M & A & P \\
\midrule
\multicolumn{9}{l}{\textit{Qwen3-8B-Base}} \\
NoGraph & 92.47 & 98.43 & 66.67 & 92.03 & 94.55 & \textbf{89.80} & 42.74 & 18.18 \\
Shuffled & 93.28 & 98.01 & 69.70 & 88.49 & 94.82 & 78.57 & 39.11 & 27.27 \\
All-evidence res. & 93.28 & 98.72 & 63.64 & 88.35 & 96.26 & 78.57 & 37.71 & 18.18 \\
Random-$k$ & 95.16 & 99.78 & 45.45 & 90.23 & 97.47 & 70.92 & 68.44 & 90.91 \\
Similarity Top-$k$ & 94.89 & \textbf{99.85} & 42.42 & 90.70 & 97.76 & 69.90 & 69.55 & \textbf{100.00} \\
True (ours) & \textbf{97.58} & 99.78 & \textbf{72.73} & \textbf{92.84} & \textbf{98.73} & 83.16 & \textbf{71.23} & \textbf{100.00} \\
\midrule
\multicolumn{9}{l}{\textit{Llama-3.1-8B}} \\
NoGraph & 93.82 & 98.55 & 78.79 & 90.03 & 95.18 & 82.65 & 38.27 & 31.82 \\
Shuffled & 93.82 & 98.06 & 78.79 & 86.41 & 96.22 & 76.53 & 38.27 & 18.18 \\
All-evidence res. & 91.40 & 98.27 & 63.64 & 90.56 & 94.40 & \textbf{86.22} & 34.92 & 13.64 \\
Random-$k$ & 94.62 & \textbf{99.88} & 39.39 & 88.76 & 98.24 & 65.31 & \textbf{65.92} & \textbf{81.82} \\
Similarity Top-$k$ & 94.62 & 99.85 & 39.39 & 87.15 & 97.72 & 62.24 & 65.08 & \textbf{81.82} \\
True (ours) & \textbf{98.66} & 99.78 & \textbf{84.85} & \textbf{91.90} & \textbf{98.62} & 71.94 & \textbf{65.92} & \textbf{81.82} \\
\bottomrule
\end{tabular*}\par
\vspace{3pt}
\begin{minipage}{\linewidth}A/P/M: affected, preserved, and affected multihop claims (SciFact has no M). All evidence remains visible to the main LM in every condition; the arms differ only in the residual branch. Random and Similarity use gold evidence-count budgets.\end{minipage}
\end{table}

\subsection{The multihop gain requires updated intermediate sources}
\label{sec:results-propagation}

At the matched EB $R=3$ and FLD $R=4$ configurations, the multihop gain requires updated intermediate sources. Across all three Qwen seeds, dynamic propagation improves over matched StaticSource training by 34.34 points on EntailmentBank (SD 4.63) and 9.01 on FLD (SD 3.83; Table~\ref{tab:mechanism-core}). Matched StaticSource freezes sources at $z^{(0)}$ while retaining target updates and the remaining architecture. It retains most FLD affected/preserved accuracy (93.53/97.75 versus 95.83/98.76 mean A/P), localizing the larger gain to multihop revision. On the source-disjoint FLD extension B test, freezing sources within the same trained checkpoint lowers M-Joint from 79.38\% to 37.37\% (Qwen) and 81.70\% to 41.24\% (Llama). Matched training and fixed-checkpoint interventions establish the contribution of updated sources (Appendix~\ref{app:repeats}).

The gain is configuration-dependent: shallow FLD $R=2$ misses changes in both depth strata, and the complete sweep is non-monotonic. A fixed-checkpoint $R=2$ ablation nevertheless shows a large residual contribution: removing the learned graph residual lowers M-Joint by 42.35/41.84 points. Source-freezing effects at this shallow configuration have intervals spanning zero, separating the clear residual benefit from the source-update gains at deeper configurations (Appendix~\ref{app:r2-errors}).

Qwen source-trajectory exchanges causally redirect native prediction margins at fixed receiving decoder states (Appendix~\ref{app:revision-source-trajectory}).

\begin{table}[!htbp]
\centering\caption{\textbf{Updated sources improve propagation; decoder context redirects readout.} Top: three-seed Qwen mean multihop Joint (\%); Gain averages paired per-seed differences. Bottom: second-state partial-minus-full logit margins, graph-recoverable FLD (121 claims/89 sources), True R4.}
\label{tab:mechanism-core}
\setlength{\tabcolsep}{6pt}
\begin{tabular*}{\linewidth}{@{\extracolsep{\fill}}lrrr@{}}
\toprule
Source-update control & Dynamic & StaticSource & Gain \\
\midrule
EB, $R=3$, three-seed mean & 94.95 & 60.61 & +34.34 \\
FLD, $R=4$, three-seed mean & 91.84 & 82.82 & +9.01 \\
\midrule
Readout decomposition & Original main & Diagonal main & Fixed residual \\
\midrule
Qwen & 13.78 & 0.73 & $-5.90$ \\
Llama & 16.73 & 1.61 & $-9.52$ \\
\bottomrule
\end{tabular*}
\end{table}

\subsection{The same endpoint, re-paired, is read differently}
\label{sec:results-recombination}

We now hold an endpoint fixed and vary only its companion. On the graph-recoverable cohort (121 partial claims, 89 sources), the original pairs score 94.94\% Joint for Qwen and 91.01\% for Llama. Pairing the same partial endpoint with a copy of itself, so that the correct answer is partial at both positions, drops Joint to 11.24\% and 4.49\% (Figure~\ref{fig:v7-headline}a). The full diagonal, built from the same claims, stays at 98.88\%/98.31\%, and the full 133-claim/97-source cohort shows the same pattern (Appendix~\ref{app:endpoints}). All three Qwen seeds reproduce the collapse (Table~\ref{tab:readout-three-seed}); EB concentrates failure in multihop targets despite the same missing composition outside that stratum (Appendix~\ref{app:core-followup}). For the two reference checkpoints, the loss sits almost entirely in the second position: first-position partial accuracy is 88.20\%/86.52\%, second-position 15.73\%/10.11\%. A largely preserved first judgment is followed by an unreliable second readout.

\begin{figure}[t]
\centering
\includegraphics[width=\linewidth]{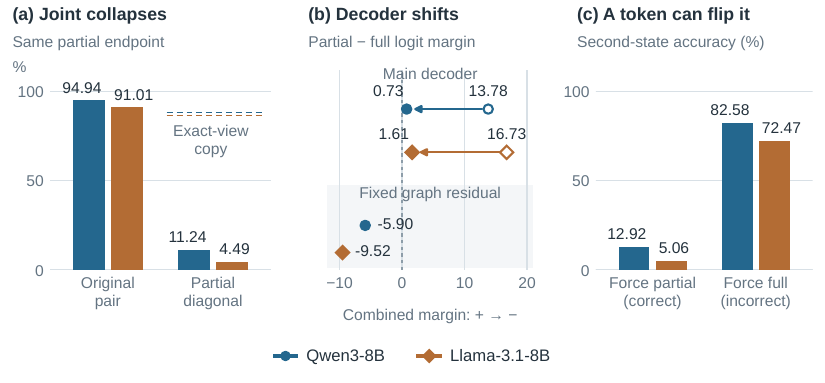}
\caption{\textbf{The graph residual holds while one token redirects the verdict.} Graph-recoverable FLD: 121 claims/89 sources, \True{} $R=4$; source-macro means. (a) Free-running Joint drops under partial-diagonal pairing. Dashed Exact-View Copy baselines reach 88.20/86.52\%; full-diagonal Joint remains 98.88/98.31\% (Qwen/Llama). (b) The main-decoder partial-minus-full margin shifts from original (open) to diagonal (filled), while the negative graph residual remains fixed; the combined margin reverses sign. (c) Conditional second-state accuracy after changing only the current first-state token. Forcing the incorrect full code improves the second judgment while making the first state wrong, leaving Joint incorrect. Paired-source effect intervals are reported in Section~\ref{sec:results-prefix}.}
\label{fig:v7-headline}
\end{figure}

\paragraph{Exact copying measures consistency.}
Exact-View Copy copies the first generated state only when both evidence/graph inputs match. This label-free rule reaches 88.20\%/86.52\% partial-diagonal Joint, equal to first-position accuracy by construction (Table~\ref{tab:exact-view-copy}). It restores consistency without a second evidence judgment. First-position quality still varies with propagation: Qwen \None{} 46.63 $<$ Similarity 51.12 $<$ \Static{} 67.42 $<$ \True{} 88.20. On non-identical inputs, it leaves the model's predictions unchanged.

NoGraph models reproduce the failure (0\% partial-diagonal Joint in both families), ruling out graph-head injection as a necessary condition. Added 14B and NF4 MoE models extend its scale coverage (Appendix~\ref{app:revision-model-scope}).

\subsection{The residual does not move; the decoder does}
\label{sec:results-decomposition}

The view-local residual $\delta$ is bitwise identical across pairings (relative $L_2$ difference 0.000). Projecting the second-state readout onto partial-minus-full vocabulary-head rows, the main-decoder margin falls from 13.78 to 0.73 logits for Qwen and 16.73 to 1.61 for Llama. The fixed residual margins remain $-5.90/-9.52$, so the combined preference reverses (Table~\ref{tab:mechanism-core}; Figure~\ref{fig:v7-headline}b). Pairing dependence therefore arises in the decoder path that sees both views and its prefix. The residual itself favors full: removing it at Qwen's fixed observed prefixes lifts partial accuracy from 15.46\% to 37.11\% but drops full accuracy from 98.97\% to zero (133 claims/97 sources; Appendix~\ref{app:readout-interventions}). Its contribution is state-dependent: unconditional removal trades partial recovery for complete loss of full-state accuracy. Propagation raises frozen-probe accuracy on failed endpoints from 60.1/40.1\% to 78.5/69.8\% for Qwen/Llama (Appendix~\ref{app:revision-probes}).

\subsection{A single preceding state token can flip the second judgment}
\label{sec:results-prefix}

The local intervention fixes the paired prompt and generated history, replacing only the current claim's first state code. Forcing partial versus full changes second-state partial accuracy from 12.92\% to 82.58\% for Qwen and 5.06\% to 72.47\% for Llama (Figure~\ref{fig:v7-headline}c): effects of +69.66 pp [60.67,78.09] and +67.42 [58.43,76.40]. Full endpoints stay above 99.4\% under either forced prefix. The correct partial prefix leaves the second-state collapse intact; the incorrect full prefix improves that judgment while making the pair wrong (Appendix~\ref{app:factorization}).

\paragraph{Crossed controls identify context-conditioned transition readout.}
We independently cross the companion evidence, the earlier generated history, and the current first-state token, holding the target evidence, residual, and output position fixed. Across four FLD checkpoints and two test cohorts, all 32 partial-target token effects are positive (19.31--92.27 pp), with positive family-adjusted lower bounds (Appendix~\ref{app:crossed}). Companion effects interact with the forced token, and earlier-history effects reach 30.95 points. Prospective extension C (36 claims/28 additional sources) gives 16/16 positive estimates and 15/16 positive simultaneous lower bounds; the remaining interval spans zero. Thus the state token is a strong causal route within a readout also conditioned on companion evidence and history.

\paragraph{The failure survives changes to the interface.}
Consistently permuting state codes leaves Qwen partial-diagonal Joint at 11.97\%/6.93\% on primary/extension B tests. Reversing output order also preserves the failure in both models, alongside high full-diagonal accuracy (Table~\ref{tab:interface-controls}). The failure survives both digit reassignment and temporal-order reversal. Configuration comparisons and the training-only transition reference appear in Appendices~\ref{app:factorization}--\ref{app:crossed}.

Replacing K/V for the preceding label in blocks 1--32 recovers 28/39 conditional second judgments (Appendix~\ref{app:revision-label-kv}). Label effects also occur in NoGraph models and synthetic conflict states. For conflict states, first- and second-position free-generation accuracies are comparable (Appendix~\ref{app:revision-conflict}).

\subsection{\texorpdfstring{Training coverage improves preservation with trade-offs}{Training coverage improves preservation with trade-offs}}
\label{sec:results-training}

Training on the missing composition improves preservation and exposes a dosage-dependent redistribution of errors. Replacing 321 of 3,209 Qwen FLD training pairs with partial-preservation examples (Partial10) raises all-partial diagonal Joint from 9.77\% to 79.12\%. Matched Full10 uses full-preservation replacements and reaches only 9.39\% (Appendix~\ref{app:core-followup}). Both interventions lower original-task accuracy: M is 94.39\% originally, 84.69\% for Partial10, and 81.63\% for Full10. The Partial10-minus-Full10 contrast is $+3.06$ pp $[-2.04,8.67]$, showing M regression under both replacement controls. In contrast, Code~0 preservation is 7.20\% versus 98.05\%; 389/410 no-coverage endpoints are incorrectly emitted as partial/partial under Partial10. Replacing only 32 pairs (Partial1) reaches 44.35\% partial preservation while retaining 95.72\% Code~0 and 95.72\% A accuracy (Table~\ref{tab:coverage-cost}). Lower-dose augmentation delivers a better preservation--revision tradeoff. Token effects in the four augmented models vary in direction and across contexts. Partial1's diagonal interval spans zero, but its effect remains +53.61 pp with full companion evidence and history (Appendix~\ref{app:revision-augmentation}).

Synthetic cover81 training includes all 81 transitions and raises recoverable partial Joint from 11.24\% to 49.44\%. A +21.35 pp conditional label effect remains. Withholding all training 3$\to$3 occurrences (loo33) lowers code-3 preservation on both original and synthetic evaluations. See Appendix~\ref{app:revision-coverage} for construction and matched evaluations.

\subsection{\texorpdfstring{Controlling label visibility improves preservation}{Controlling label visibility improves preservation}}
\label{sec:results-factorized}

Endpoint-factorized readout retains both evidence views with separate generation histories and KV caches. Across all three Qwen seeds, it raises graph-recoverable partial Joint from $15.36\pm7.14$ to $90.64\pm1.72$\%. On all partial endpoints, diagonal Joint is 45.27\%, close to Exact-View Copy's 44.64\%; crucially, on non-identical, coverage-preserving inputs it improves Joint from 11.45\% to 45.23\%, where exact copying does not apply. Mean original A/P/M changes are $-1.92/-0.68/-2.72$ points (Table~\ref{tab:readout-three-seed}).

Shared and Masked use identical training pairs, paired grammar, targets, loss weights, updates and main-decoder forward-token budget. Both recompute prefixes. Masked replaces the other temporal endpoint's generated state codes with a fixed non-state token while both evidence views and the current endpoint's history remain visible. This matched design isolates label visibility without adding partial-preservation training. N1 pairs views missing different necessary premises, with both targets partial (740 pairs/174 sources); N2:partial deletes irrelevant evidence (330/103).

\begin{table}[t]
\centering
\begingroup
\caption{Three-seed Qwen3-8B source-macro Joint accuracy (\%). N1/N2:partial test preservation; A/P/M use original FLD. Shared is the matched control for Masked, whereas Factorized changes the interface.}
\label{tab:revision-main-visibility}
\begin{tabular}{lrrrrr}
\toprule
Method & N1 & N2:partial & A & P & M \\
\midrule
Shared & 8.37 & 6.20 & 95.76 & 98.46 & 92.35 \\
Masked & 59.67 & 27.71 & 93.73 & 98.36 & 88.44 \\
Factorized & 59.79 & 25.68 & 93.82 & 98.13 & 89.46 \\
\bottomrule
\end{tabular}\par
\endgroup
\end{table}

Across three seeds, Masked improves N1 by +51.30 pp [46.18,56.26] over Shared, with A/P/M changes of $-2.03/-0.10/-3.91$ pp. At reference checkpoints, copying when the first prediction is partial nearly matches Masked's N1 (65.23/65.63\%) but has much lower A/M accuracy.

Shared/Masked average 3.994/3.985 s per complete pair, versus 2.491 s for cached Joint and 4.132 s for Factorized (two calls). Masked adds no observed latency over matched Shared. Both cost about $1.6\times$ cached Joint (Appendix~\ref{app:revision-runtime}).

\subsection{\texorpdfstring{Causal label effects persist with predicted graphs}{Causal label effects persist with predicted graphs}}
\label{sec:results-predicted}

The fixed Qwen $R=4$ checkpoint retains both effects when oracle graphs are replaced at inference by cross-fitted predicted graphs on the same 133-claim/97-source FLD cohort. The dynamic-minus-frozen-source gain attenuates from 42.27 to 32.47 points; the preceding-token effect from 67.01 to 55.67. Partial-diagonal first/second accuracy remains sharply separated (75.26\%/13.92\%), versus 92.27\% full-diagonal Joint. Thus the propagation/readout dissociation persists with imperfect learned structure in this fixed Qwen $R=4$ checkpoint (Appendix~\ref{app:predicted}).

Consumers trained on predicted graphs retain causal conditional label effects of +18.85/+17.31 pp for Qwen/Llama. Residual removal also confirms graph-pathway use in both trained consumers (Appendix~\ref{app:revision-predicted-consumers}).

\section{Conclusion}
\label{sec:conclusion}
Updating intermediate hypergraph sources improves multihop revision, yet a single preceding state token can still redirect a later judgment with fixed target evidence and graph residual. Frozen probes and source-trajectory interventions further reveal decodable correct-state information and causal influence on native predictions. In this setting, an unseen preservation composition exposes the dissociation. Causal interventions locate a strong route through shared autoregressive context, alongside contributions from companion evidence and earlier generation history. The pattern persists when oracle graphs are replaced with imperfect predicted graphs, suggesting that the dissociation is not an artifact of oracle graph access. Training on the missing composition improves preservation but redistributes errors, whereas endpoint-factorized generation substantially improves preservation with measured original-task costs. A matched Shared/Masked comparison further isolates generated-label visibility within the paired format: across three Qwen seeds, Joint accuracy on differing-premise views warranting the same partial state rises from 8.37\% to 59.67\%, at affected/preserved/multihop Joint costs of 2.03/0.10/3.91 percentage points. These findings motivate controlling generation histories to reduce avoidable readout coupling while retaining propagation benefits for evidence-defined endpoint judgments.

\par
\endgroup
\FloatBarrier
\label{end:main}

\clearpage
\subsection*{AI use statement}
We used generative AI tools to identify relevant literature and to assist with drafting and polishing portions of the manuscript. The authors developed the research ideas and methodology, designed and conducted the experiments, and analyzed and interpreted the results. We reviewed and edited all AI-assisted text and take full responsibility for the paper’s content, claims, and conclusions.

\subsection*{Ethics statement}
This study uses source-disjoint tests from reasoning and fact-checking corpora. Support/opposition states describe registered evidence coverage, not calibrated probabilities or guaranteed truth. We disclose oracle inputs, distribution limits, and negative results.

\subsection*{Reproducibility statement}
Sections~\ref{sec:task}--\ref{sec:experiments} define the task, model, and evaluation; appendices detail training, complete results, cohorts, and controls. Research artifacts bind data, configurations, predictions, and result hashes; scripts regenerate figures and tables from these records. Checkpoint selection, provenance, and batch-replay differences are documented. All quantitative claims use completed evaluations. We will release our code and constructed intervention datasets upon acceptance.

\renewcommand{\bibfont}{\raggedright}

\clearpage
\appendix
\raggedbottom
\FloatBarrier
\Needspace{7\baselineskip}
\section{Evaluation provenance, chronology, and statistics}
\label{app:test-provenance}

\paragraph{Train--test isolation.}
The primary tests contain 374 pairs from 186 sources (EntailmentBank), 629/400 (FLD), and 179/179 (SciFact). Source components link shared identifiers across examples and versions. Training and test have zero overlap in registered source components, normalized evidence--claim endpoints, and pair identifiers. The source-disjoint FLD extension test comprises three mutually disjoint blocks, each also disjoint from the primary test and training (Table~\ref{tab:fld-test-provenance}). This audit establishes separation of registered sources and normalized endpoints; linguistic templates and pretraining provenance lie outside its scope.

\paragraph{Fixed main evaluation and targeted follow-ups.}
The initial protocol fixed the complete matched-$R=2$ structure comparison, the True $R=2,3,4,5$ sweep, and six training epochs before training began. All 54 main trained configurations report epoch~6, with no best-epoch selection, and the complete sweep is reported. Follow-up propagation and readout studies selected EB $R=3$ and FLD $R=4$ after observing the initial sweep, then fixed those configurations before repetitions and extension evaluation. Diagnostics on the primary test use the same underlying endpoints; recombinations introduce new pairings rather than new sources.

\paragraph{Extension protocols.}
Extension A froze its 800-source admission, training controls, and prefix-by-residual analysis on September 20; B froze its separate 800-source admission and readout/source-freezing protocol on September 21. Their first evaluations replicate the corresponding fixed comparisons on new source-disjoint cohorts. The later crossed attribution study also evaluates B. Extension C is the prospective replication of that crossed study: four checkpoints, all eight cells, eligibility, and the family of 16 primary contrasts were fixed before any predictions on the additional sources on September 25. It uses all 36 eligible claims from 28 sources; its evaluation denominator is this mechanism cohort. An audit against 582 historical data files found zero admitted source or normalized-endpoint overlap. The 200-source pilot of A is a subset of A and is counted once.

\begin{table}[!htbp]
\centering
\caption{\textbf{FLD test provenance and mechanism cohorts.} The primary test and all three extension blocks are disjoint from training and one another in registered source components and normalized evidence--claim endpoints. Pairs and sources describe each constructed block; $M$ and partial/full cells give claims/sources. Block C evaluates only its 36-claim/28-source partial/full mechanism cohort, so its evaluation denominator is that mechanism cohort.}
\label{tab:fld-test-provenance}
\setlength{\tabcolsep}{5pt}
\begin{tabular}{lrrrr}
\toprule
Test cohort & Original pairs & Sources & $M$: $n/s$ & Partial/full $M$: $n/s$ \\
\midrule
Primary & 629 & 400 & 135/98 & 133/97 \\
Extension A & 1277 & 800 & 247/189 & 246/189 \\
Extension B & 1288 & 800 & 250/194 & 242/189 \\
Extension C & 207 & 127 & 37/29 & 36/28 \\
\midrule
Extension inventory & 2772 & 1727 & 534/412 & 524/406 \\
\bottomrule
\end{tabular}
\vspace{2pt}
\begin{minipage}{\linewidth}
Extension A supplies the prefix-by-residual controls; B supplies endpoint-factorization, source-freezing and crossed attribution; C supplies the prospective crossed-attribution replication. Blocks A, B and C use separate frozen admission and analysis protocols. The 200-source pilot is a subset of A and is counted once. Each cohort reports the effect defined by its intervention protocol.
\end{minipage}
\end{table}

\paragraph{Aggregation.}
For a claim-level score $z_{spc}$ in source component $s\in\mathcal S$, pair $p\in\mathcal P_s$, and evaluation scope $C_{sp}$, we compute
\begin{equation}
\operatorname{Score}=\frac{1}{|\mathcal S|}\sum_{s\in\mathcal S}\frac{1}{|\mathcal P_s|}\sum_{p\in\mathcal P_s}\frac{1}{|C_{sp}|}\sum_{c\in C_{sp}}z_{spc}.
\end{equation}
Only pairs and sources with a nonempty scope enter its denominator. Source-macro and micro counts are retained separately. An empty multihop scope is undefined, not zero. Diagonal endpoint accuracy first averages the two predictions for the same semantic endpoint within a claim, then follows the same aggregation.

State-specific repair summaries (Table~\ref{tab:coverage-cost}) average diagonal endpoint observations within original pairs, then sources. Readout-interface comparisons (Table~\ref{tab:readout-three-seed}) first average repeated views or directions within each claim. These conventions agree on the all-partial cohort, where each claim contributes one eligible endpoint; other states can include both endpoints of a claim.

\paragraph{Uncertainty and denominators.}
We report each block under its actual intervention protocol and source denominator. The extension inventory has 2,772 pairs from 1,727 sources; each protocol uses its own evaluation cohort. In particular, A's 246 eligible claims from 189 sources and B's 242/189 are different cohorts. Ordinary fixed-checkpoint intervals use 10,000 paired-source bootstrap resamples. Crossed attribution uses a family of eight contrasts per checkpoint/cohort (four partial-target and four full-target contrasts); extension C uses 100,000 resamples and approximate two-sided Bonferroni intervals for its predeclared family of 16 partial-target contrasts. Training-seed SDs and conditional source intervals quantify different variation and are reported separately.

\paragraph{\texorpdfstring{Scope of the supplementary controls.}{Scope of the supplementary controls.}}
\label{app:revision-provenance}
\par
N1 and N2 are development edits of the original FLD evaluation sources, held out from training. N1 contains 740 pairs from 174 sources, and the reported N2:partial subset contains 330/103. The original A/P/M evaluation is unchanged. The 133-claim/97-source primary diagnostic, its 121/89 graph-recoverable subset, the 276-observation/174-source all-partial cohort, and the 410/257 code-0 cohort answer different questions and retain separate denominators. The failed-partial probe subsets are further selected by each model's own failure, giving 102/79 for Qwen and 109/81 for Llama. The full-state probe control uses the primary diagnostic rather than these failure-selected subsets.

The synthetic nine-state evaluation set is constructed from upstream FLD validation sources and used for development diagnostics. Training uses separate source data. The cover81/loo33 code-3 analysis and the conflict-label intervention use the same synthetic pool and share sources. The 432 conflict-partial endpoint observations form the code-4/5/7 subset of the conflict diagonal targets. Their free-generation measurements complement the fixed-prefix intervention on this shared pool. Table~\ref{tab:revision-loo33} averages diagnostic variants or directions within a claim, claims within a base pair, pairs within a source, and then sources equally. Its 191/127 original-FLD and 618/103 synthetic observation/source counts are not micro-accuracy denominators.

The source-trajectory study uses 45 training-disjoint sources in original-pair contexts, separate from the failed-diagonal probe cohort. Its reference-run stratification by partial/full source state is retrospective. The K/V study reports replay-consistent natural failures, not the full diagnostic population. Consumers trained on predicted graphs have their own primary evaluation (471 pairs/300 sources) and diagnostic (208 claims/130 sources). These differ from the 133/97 cohort of the original inference-only graph-swap experiment.
\par

\paragraph{\texorpdfstring{Uncertainty for the supplementary comparisons.}{Uncertainty for the supplementary comparisons.}}
\par
The three-seed Shared/Masked source interval averages paired seed differences within each source before resampling sources. It is an exploratory pointwise 95\% interval conditional on these checkpoints, without multiplicity adjustment, rather than an interval over training randomness. The four primary conflict-code contrasts in each cohort use adjusted source-bootstrap intervals (98.75\% per contrast). Trajectory-margin intervals are pointwise 95\% source intervals. Training-seed summaries, fixed-checkpoint source intervals, replay agreement and free-generation accuracy measure different quantities. The supplementary controls were developed after the original study and are separate from the pre-specified extension-C replication above.
\par

\FloatBarrier
\Needspace{7\baselineskip}
\section{Implementation details}
\label{app:protocol}

\paragraph{Optimization.}
All trained state-prediction conditions use completion-token cross-entropy with no auxiliary loss, Adam with decoupled weight decay (AdamW; moment decays $\beta_1=0.9$, $\beta_2=0.999$, numerical stabilizer $\epsilon=10^{-8}$, weight decay zero), learning rate $8\times10^{-5}$, warmup ratio 0.03, and gradient norm clipping at 1.0. Training lasts six epochs with effective batch size 16 pairs and microbatch size one. LoRA targets query, key, value, attention output, gate, up, and down projections; its rank is $r_{\mathrm{LoRA}}=64$, $\alpha=32$ (scaling $\alpha/r_{\mathrm{LoRA}}=0.5$), and dropout is 0.05. Graph rank is 16 and graph learning rate is $8\times10^{-5}$. The original two-8B experiments use bfloat16, scaled dot-product attention, non-reentrant gradient checkpointing, and no quantization. The sequence cap is 16,384 tokens; overlength examples fail admission rather than being silently truncated.

LoRA plus the graph branch trains 174.78M parameters for Qwen and 167.97M for Llama (2.13\%/2.09\% of the respective frozen base parameter counts); the graph branch has 196,640 parameters. Ranks and learning rates are fixed across the propagation/readout comparison.

\paragraph{Selection and decoding.}
The main sweep evaluates the test set after each epoch; every condition reports fixed epoch~6 without checkpoint selection. The remote repetitions and follow-up training controls evaluate only after epoch~6. The seed-44 propagation repetitions use RTX~3090 GPUs rather than A800 GPUs, with the same model revision, data, training hyperparameters, and decoding; hardware-dependent numerical differences can affect greedy decoding. Greedy decoding uses one beam and no sampling, with a per-input generation budget determined by the output grammar. Paired-task evaluation batches contain four pairs. The paired task generates freely over the full native vocabulary. The output grammar assigns before/after state codes to each claim ID, and invalid pairs are recorded explicitly. Gold targets enter supervised training and post-generation evaluation, not inference inputs.

\paragraph{View-local evidence representations and controlled readout.}
The auxiliary sequence for each view lists its evidence before all query claims; its hidden states come from a different forward context than the joint-pair decoder, with shared LM and LoRA parameters.
For hidden dimension $D$, let $h_j^{\mathrm{view}}$ be the final-normalized hidden vector at position $j$ and $T_n$ the token positions of node $n$. Evidence node $e$ pools $T_e$; claim node $c$ uses its final token:
\begin{equation}
 z_e^{(0)}=\frac{1}{|T_e|}\sum_{j\in T_e}h_j^{\mathrm{view}},
 \qquad z_c^{(0)}=h_{\operatorname{last}(T_c)}^{\mathrm{view}}.
 \label{eq:node-init}
\end{equation}
The output grammar identifies the claim and endpoint at each state-code position; \texttt{before\_view} maps that endpoint to its evidence view.
The corresponding residual modifies the final-normalized main hidden state used to predict the next token, immediately before the vocabulary head.
Other positions receive zero residual. Head-local injection keeps propagated contributions outside the transformer stream and KV cache, so they can remain fixed while decoder context changes. Generated states remain in the joint prefix, coupling endpoint judgments despite view-local graph branches.

\paragraph{Training objective and graph initialization.}
For batch $B$, completion-token positions $Y_i$, target tokens $a_{i,j}$, and visible groups $\mathcal G_{i,v}$ for example $i$ and view $v$, the training objective is
\begin{equation}
 \mathcal L_{\mathrm{CE}}=
 -\frac{1}{|B|}\sum_{i\in B}\frac{1}{|Y_i|}
 \sum_{j\in Y_i}\log p_\theta(a_{i,j}\mid x_i,\mathcal G_{i,0},\mathcal G_{i,1},a_{i,<j}).
 \label{eq:pair-ce}
\end{equation}
Training uses teacher forcing, averaging completion-token CE within each pair and then across pairs; only LoRA and graph parameters are trained, while the base model and native vocabulary head remain frozen.
The completion includes claim identifiers, separators, state codes, and the end-of-sequence (EOS) token; prompt tokens are masked. Graph inputs are omitted for \None{}. The shared projections have dimensions $W_{\downarrow}\in\mathbb R^{16\times2D}$ and $W_{\uparrow}\in\mathbb R^{D\times16}$. The two polarity vectors $s_{p_g}\in\mathbb R^{16}$ are learned and initialized to ones, so negative polarity is not a fixed sign inversion. The up-projection is zero-initialized.

\paragraph{Frozen retrieval encoder.}
Similarity uses \texttt{Alibaba-NLP/gte-Qwen2-1.5B-instruct}, revision \texttt{a9af15a6372d7d6b25e9fb07c2ccb9e1fe645644}. Claims receive the prefix \texttt{Instruct: Retrieve evidence relevant to the given claim.}, followed by a newline and \texttt{Query: }; evidence receives no prefix. We take the final non-padding token vector, normalize it in $L_2$, rank evidence by cosine similarity, and break ties by evidence ID. Encoding uses bfloat16 without text truncation, with a 16,384-token admission cap. The encoder is frozen, with no supervised fitting or threshold calibration. Each claim/view budget equals its number of unique visible gold evidence ancestors; a zero budget yields no retrieval group.

\paragraph{Checkpoints and inference reproducibility.}
Artifacts bind model identity, configuration, data, code, epoch, and predictions. Attention and key--value caches are isolated per input; batch composition does not provide access to other examples. Bfloat16 greedy predictions can nevertheless vary across batch shapes or hardware. Diagnostic original pairs are therefore freshly decoded in matched quartet batches, and fixed-batch repeat checks accompany the local interventions. Comparisons use those matched outputs rather than archived predictions from another execution context.

\FloatBarrier
\paragraph{Source-specific construction.}
EntailmentBank uses proof leaves as evidence and grouped proof steps for intermediate claims and the hypothesis. Its test has 187 proof-leaf deletions and 187 redundancy controls (duplicate a leaf and its dependent groups, then delete the original). FLD uses supplied facts/rules and admitted forward/refutation proofs, considers used/unused evidence deletions, and admits quantifier-free instances only when SAT checks agree with full support/opposition at both endpoints; partial versus none remains proof-coverage dependent. SciFact uses abstract sentences and rationale sets, with 23 sentence deletions and 156 rationale-set deletions. All labels are recomputed after intervention; temporal direction is assigned independently. Targets use registered $\mathcal H$; propagation receives $\mathcal G_v$, which omits entire groups with missing source identifiers.

\FloatBarrier
\paragraph{Representational scope.}
Codes 0, 1, 2, 3, and 6 denote none/none, none/partial, none/full, partial/none, and full/none, respectively. States 4, 5, 7, and 8 represent simultaneous nonzero support and opposition. The main corpora instantiate the five single-polarity states listed above. The supplementary synthetic evaluation also includes simultaneous support and opposition. Registered coverage also differs from unconstrained logical entailment: the partial/none distinction depends on the admitted proof or rationale structure. This is why the visible-graph recovery audit accompanies the endpoint diagnostic.

\Needspace{7\baselineskip}
\paragraph{\texorpdfstring{Matched label visibility and generation cost.}{Matched label visibility and generation cost.}}
\label{app:revision-implementation}
\par
Shared and Masked are separately trained with the same training pairs, paired grammar, targets, loss weights, updates and main-decoder forward-token budget. Both recompute prefixes state by state during training and inference. Before predicting a state for one temporal endpoint, Masked replaces the other endpoint's already generated state codes in the prefix with the single non-special, non-state token \texttt{?}, preserving token positions and sequence length. Evidence views, claim identifiers, output syntax and the current endpoint's own history remain available. This changes token content, not the attention mask. Neither arm adds partial-to-partial training. Replacing labels at inference with Shared weights frozen is a separate diagnostic, whose invalid completions remain errors. Original Joint uses full-sequence training and cached decoding, so it is not the matched implementation control for Masked.

We measure runtime on 100 fixed pairs, using batch size one and BF16 on three exclusively held A800s, with three checkpoints per method. Loading and warm-up are excluded. Each measurement covers a complete endpoint pair, including both generation calls for Factorized and Partial1+Factorized. Median/p95 statistics are computed within each GPU/seed block, averaged across GPUs within a training seed and then across the three seeds. A decoding call can contain multiple forward passes. Table~\ref{tab:revision-runtime} reports observed costs for these implementations, not an implementation-independent complexity bound.
\par

\paragraph{\texorpdfstring{Transition coverage and model extensions.}{Transition coverage and model extensions.}}
\par
For Qwen3-8B-Base at True $R=4$, cover81 replaces 1,152 of 3,209 training pairs with logically checked two-chain FLD composites: 64 for each of nine diagonal transitions and eight for each of 72 off-diagonal transitions. The other 2,057 pairs and paired output grammar are unchanged, while training-token volume increases by 10.79\%. loo33 replaces the 64 composites whose final claim is 3$\to$3 by eight additional pairs for each other diagonal transition. Entire pairs, including intermediate claims, are replaced. All-claim 3$\to$3 occurrences fall from 102 to zero, including 38 non-hypothesis occurrences. Code 3 remains in other transitions. Both retain 3,209 pairs, six epochs and 1,206 updates. These controls vary composition frequencies and do not isolate coverage as the only changing variable.

The supplementary scale diagnostic includes Qwen3-14B-Base and Qwen3-30B-A3B-Base. The latter is an NF4 mixture-of-experts model with approximately 3B active parameters, not a dense 30B model. The no-quantization setting above describes the original two-8B experiments. The diagnostic covers ten checkpoints: three seeds each for Qwen-8B, Llama-8B and Qwen-14B, plus one MoE checkpoint. Matched masking is evaluated on Qwen, not across this entire scale grid.
\par

\section{Propagation controls and depth}
\label{app:distribution}

\subsection{Matched propagation controls}
\label{app:repeats}
Table~\ref{tab:static} combines all matched propagation seeds and the additional FLD reference arms.

\begin{table}[!htbp]
\centering
\caption{Qwen propagation repetitions, fixed epoch 6. Top: all matched dynamic/StaticSource M scores and paired-source 95\% intervals (pp), at EB $R=3$ (33 sources) and FLD $R=4$ (98 M sources). Mean gains are 34.34 (SD 4.63) and 9.01 (SD 3.83); SD is across training runs, not sources. Bottom: all FLD reference and propagation runs, A/P/M source-macro percentages on the common primary test.}
\label{tab:static}\label{tab:eb-propagation-three-seed}\label{tab:seeds}\label{tab:seed-summary}
\begin{tabular}{llrrr}
\toprule
Data & Seed & Dynamic M & StaticSource M & Gain [95\% interval] \\
\midrule
EB & 42 & 96.97 & 57.58 & +39.39 [24.24,54.55] \\
EB & 43 & 93.94 & 63.64 & +30.30 [12.12,48.48] \\
EB & 44 & 93.94 & 60.61 & +33.33 [18.18,48.48] \\
FLD & 42 & 95.41 & 84.18 & +11.22 [5.10,17.86] \\
FLD & 43 & 92.86 & 81.63 & +11.22 [4.59,17.86] \\
FLD & 44 & 87.24 & 82.65 & +4.59 [$-2.55$,11.73] \\
\bottomrule
\end{tabular}

\begin{tabular}{lrrr}
\toprule
Condition & Seed 42 A/P/M & Seed 43 A/P/M & Seed 44 A/P/M \\
\midrule
NoGraph & 92.03/94.55/89.80 & 87.62/95.23/82.65 & 87.75/95.20/77.04 \\
Similarity & 90.70/97.76/69.90 & 92.03/97.67/75.00 & 89.89/96.78/73.47 \\
True & 96.45/98.93/95.41 & 96.25/98.39/92.86 & 94.78/98.98/87.24 \\
StaticSource & 93.78/97.45/84.18 & 93.11/97.76/81.63 & 93.71/98.03/82.65 \\
\bottomrule
\end{tabular}
\end{table}

Separately trained StaticSource retains target updates, trainable parameters, and gradient flow, matching dataset, seed, graph, and rounds. All six dynamic-minus-static M estimates are positive; the FLD seed-44 source interval includes zero. Training-seed SDs and fixed-checkpoint source intervals measure different uncertainty.

\paragraph{Source-trajectory intervention.}
\label{app:revision-source-trajectory}
\par
To test whether intermediate-source information influences native predictions, we exchange source trajectories in the reference Qwen checkpoint while fixing model weights and the receiving decoder state. We compare state-changing and same-state donors on 45 training-disjoint sources in original-pair contexts. State-changing donors supply opposite-endpoint source vectors at each round; target updates and residuals are recomputed. Same-state donors delete evidence unused by any visible group. This cohort is separate from the failed-diagonal representation-probe cohort. Self-swaps reproduce the baseline. Table~\ref{tab:revision-source-trajectory} reports the change in the native counterfactual logit margin, not an accuracy difference. The partial/full source-change subgroup contains 24 cases. Its seed-42 stratification is retrospective.
\par

\begin{table}[!htbp]
\centering
\caption{Qwen source-trajectory exchange at fixed receiving decoder state. Effects compare state-changing with same-state donors. Brackets are pointwise 95\% source-bootstrap intervals. The subgroup column gives point estimates. These are logit-margin changes, not percentage points.}
\label{tab:revision-source-trajectory}
\begin{tabular}{lcc}
\toprule
Counterfactual direction & All 45 sources & 24 state-change cases \\
\midrule
Toward full & $+7.94\ [6.41,9.52]$ & $+3.46$ \\
Toward partial & $+8.28\ [6.63,9.88]$ & $+3.85$ \\
\bottomrule
\end{tabular}\par
\end{table}

\par
The matched source-update controls establish multihop utility, and the trajectory exchanges show that intermediate-source information causally influences native prediction margins.
\par

\paragraph{Fixed-checkpoint source freezing.}
On extension B, source freezing at inference preserves the trained weights, graph topology, target updates, and readout interface, but supplies initial source states at each propagation round. Qwen $R=4$ M-Joint drops from 79.38\% to 37.37\%; Llama drops from 81.70\% to 41.24\% (250 claims/194 sources). This intervention complements the separately trained StaticSource comparison. It differs from zeroing the graph residual at the vocabulary head, which tests the immediate contribution of the entire residual rather than intermediate-source updating.

\Needspace{7\baselineskip}
\subsection{Diagnosing the shallow FLD deficit}
\label{app:r2-errors}

\paragraph{Registered intervention depth.}
The depth field records affected claims with $d\geq2$; missing entries must not be treated as depth zero. EntailmentBank test has 33 multihop claims, all at $d=2$. FLD has 98 at $d=2$ and 37 at $d=3$. SciFact has no multihop scope. Table~\ref{tab:dependency-depth} reports every observed stratum for the seven reported conditions, separately from neural rounds $R$.

Depth-level effects are non-monotonic: Llama FLD $d=3$ scores 70.27\% at $R=4$, below NoGraph's 75.68\%, but 81.08\% at $R=5$. Each $R$ is separately trained. Sources can span depths, so aggregate M must be reconstructed from claim records rather than averaged over strata. The complete sweep remains in Appendix~\ref{app:full-results}.

\begin{table}[!htbp]
\centering
\caption{Joint accuracy by registered intervention-propagation depth $d$, on the evaluation partition. The $n/s$ column gives claims / source components. Scores are source-macro percentages; $d$ is a data annotation and $R$ is the model's message-passing round count. All observed multihop depths are retained.}
\label{tab:dependency-depth}
\setlength{\tabcolsep}{4pt}
\begin{tabular}{@{}rrrrrrrrr@{}}
\toprule
 & & NoGraph & \multicolumn{4}{c}{True} & Random & Similarity \\
\cmidrule(lr){4-7}
$d$ & $n/s$ & $R{=}0$ & $R{=}2$ & $R{=}3$ & $R{=}4$ & $R{=}5$ & $R{=}2$ & $R{=}2$ \\
\midrule
\multicolumn{9}{l}{\textbf{Qwen / EntailmentBank}} \\
2 & 33 / 33 & 66.67 & 72.73 & 96.97 & 96.97 & 96.97 & 45.45 & 42.42 \\
\addlinespace
\multicolumn{9}{l}{\textbf{Llama / EntailmentBank}} \\
2 & 33 / 33 & 78.79 & 84.85 & 96.97 & 96.97 & 96.97 & 39.39 & 39.39 \\
\addlinespace
\multicolumn{9}{l}{Qwen / FLDx2-formal} \\
2 & 98 / 98 & 89.80 & 85.71 & 91.84 & 96.94 & 95.92 & 71.43 & 69.39 \\
3 & 37 / 37 & 78.38 & 67.57 & 78.38 & 86.49 & 91.89 & 54.05 & 59.46 \\
\addlinespace
\multicolumn{9}{l}{Llama / FLDx2-formal} \\
2 & 98 / 98 & 82.65 & 72.45 & 85.71 & 95.92 & 97.96 & 63.27 & 60.20 \\
3 & 37 / 37 & 75.68 & 59.46 & 67.57 & 70.27 & 81.08 & 48.65 & 54.05 \\
\addlinespace
\bottomrule
\end{tabular}
\vspace{3pt}
\begin{minipage}{\linewidth}Each depth is aggregated as claim means within pairs, pair means within source components, and an equal-source mean. Sources may occur at multiple depths; these rows are not independent cohorts and their means should not be averaged to reconstruct the overall M score. SciFact has no registered multihop cohort. NoChange scores and all micro counts are retained in the accompanying depth audit.
\end{minipage}
\end{table}

Table~\ref{tab:r2-error-profile} distinguishes missed changes from spurious changes. Relative to NoGraph, True $R=2$ increases M-NoChange by 4.59/7.65 points (Qwen/Llama), while decreasing P-SpuriousChange by 2.55/2.00 points and improving affected non-M accuracy. Its 20 Qwen and 38 Llama unchanged multihop prediction records all assign full coverage at both endpoints. Among claims correct under NoGraph but incorrect under $R=2$, 15/19 and 22/25 become full/full; conversely, $R=2$ corrects 11 and nine formerly incorrect claims. The deficit therefore concentrates on multihop partial-coverage judgments. Full/full assigns complete coverage to both temporal endpoints, collapsing the required change in either direction.

\begin{table}[!htbp]
\centering
\caption{FLD shallow-propagation error profile (seed 42; source-macro percentages). M: 135 claims/98 sources; affected non-M: 249/249; preserved: 705/384. M-NoChange and M-WrongChange partition M errors here; all four conditions have valid outputs. The models are separately trained, so these are behavioral comparisons.}
\label{tab:r2-error-profile}
\setlength{\tabcolsep}{4pt}
\begin{tabular}{llrrrrr}
\toprule
Model & Condition & M-Joint & M-NoChange & M-Wrong & A non-M & P-Spurious \\
\midrule
Qwen & NoGraph & 89.80 & 7.65 & 2.55 & 91.16 & 3.29 \\
Qwen & True $R=2$ & 83.16 & 12.24 & 4.59 & 95.18 & 0.73 \\
Llama & NoGraph & 82.65 & 17.35 & 0.00 & 89.96 & 2.22 \\
Llama & True $R=2$ & 71.94 & 25.00 & 3.06 & 97.59 & 0.23 \\
\bottomrule
\end{tabular}
\end{table}

The depth-3 stratum has larger percentage losses, but depth-2 also declines (Table~\ref{tab:dependency-depth}). Preserving each claim's weight in the full M score, the depth-2/depth-3 contributions to the overall difference are $-4.59/-2.04$ points for Qwen and $-7.65/-3.06$ for Llama. These contributions sum to the overall loss; separately normalized depth scores do not. Supporting and opposing partial/full transitions both lose accuracy. Together, these strata localize the shortfall to missed partial-coverage changes across both polarities and depths.

\paragraph{Rounds and selection.}
Registered depth $d$ is an intervention path; $R$ counts learned updates, each using all visible groups and contextual initial states. Selecting $R$ for a new setting requires a separate tuning split and joint revision/preservation criteria. The actual selection chronology is in Appendix~\ref{app:test-provenance}.

\paragraph{Separating residual utility from source-update dependence at $R=2$.}
On the full primary FLD M cohort (135 claims/98 sources), matched inference gives normal/source-frozen/residual-zero M-Joint of 83.67/82.14/41.33\% for Qwen and 71.94/76.53/30.10\% for Llama. Normal-minus-zero is +42.35/+41.84 points, with family-of-four intervals [25.51,58.16]/[25.51,57.14]. Normal-minus-frozen is +1.53/$-4.59$, with intervals [$-2.55$,7.14]/[$-11.22$,1.02]. The residual benefit is large, whereas both source-update intervals span zero. This fixed-checkpoint contrast separates residual utility from source-update dependence; the trained $R=2$ versus NoGraph comparison measures the effect of the full training configuration. Qwen's matched normal replay differs from its historical score by 0.51 points; only matched batches enter intervention contrasts. Source freezing measures the aggregate effect of updated source activations.

\FloatBarrier
\Needspace{7\baselineskip}
\section{Endpoint recombination and readout localization}
\label{app:endpoints}
\paragraph{Construction and recovery.}
Reversal swaps before/after assignment and targets without exchanging evidence views. Diagonals duplicate one evidence view $E_v$ and its visible graph $\mathcal G_v$; labels defined by $(E_v,\mathcal H)$ and original source weights are retained. Analysis follows the original multihop cohort although diagonal targets become preserved. Partial diagonals pair familiar endpoints in an unseen preservation composition. Replay on registered $\mathcal H$ reproduces all 270 endpoint labels for 135 original M claims. Replay on filtered $\mathcal G_v$ recovers 121 of 133 partial targets (89 sources); twelve receive none (11 sources, overlapping). Admission uses visible-graph replay agreement with registered labels, not neural correctness. The scanned raw/canonicalized FLD train, test, and diagnostic inputs contain zero exact input--label conflicts.

\begin{table}[!htbp]
\centering
\caption{Endpoint recombination and position localization (source-macro \%). Each cell P/F reports partial/full endpoints of the same claims. O/R score the endpoint in the original/reversed pair; D1/D2 are diagonal positions; DJ requires both diagonal predictions correct. The endpoint mean is $(\mathrm{D1}+\mathrm{D2})/2$. Recoverability is selected by graph--label agreement, not model predictions.}
\label{tab:endpoints}\label{tab:endpoint-positions-full}\label{tab:endpoint-positions-recoverable}
\setlength{\tabcolsep}{4pt}
\begin{tabular}{llrrrrr}
\toprule
Model & Condition & O (P/F) & R (P/F) & D1 (P/F) & D2 (P/F) & DJ (P/F) \\
\midrule
\multicolumn{7}{l}{Full cohort: 133 claims / 97 sources} \\
Qwen & NoGraph R0 & 89.18/96.91 & 86.60/96.91 & 42.27/94.33 & 7.73/92.78 & 0.00/88.66 \\
Qwen & Similarity R2 & 70.10/94.85 & 66.49/95.88 & 47.94/95.88 & 7.22/97.42 & 5.15/95.36 \\
Qwen & True R4 & 94.33/98.45 & 94.33/97.94 & 82.47/98.97 & 14.95/98.97 & 11.34/98.97 \\
Qwen & StaticSource R4 & 85.05/96.39 & 82.47/95.88 & 60.82/93.81 & 6.19/96.91 & 1.03/93.81 \\
Llama & NoGraph R0 & 82.47/98.97 & 81.44/98.97 & 26.29/91.75 & 14.95/94.33 & 0.00/87.63 \\
Llama & True R4 & 91.75/97.42 & 91.75/97.42 & 85.57/98.97 & 13.40/98.45 & 8.25/98.45 \\
\midrule
\multicolumn{7}{l}{Graph-recoverable cohort: 121 claims / 89 sources} \\
Qwen & NoGraph R0 & -- & -- & 46.63/93.82 & 8.43/92.13 & 0.00/87.64 \\
Qwen & Similarity R2 & -- & -- & 51.12/95.51 & 5.62/97.19 & 3.37/94.94 \\
Qwen & True R4 & -- & -- & 88.20/98.88 & 15.73/98.88 & 11.24/98.88 \\
Qwen & StaticSource R4 & -- & -- & 67.42/94.38 & 6.74/97.75 & 1.12/94.38 \\
Llama & NoGraph R0 & -- & -- & 29.21/92.13 & 16.29/93.82 & 0.00/87.64 \\
Llama & True R4 & -- & -- & 86.52/98.88 & 10.11/98.31 & 4.49/98.31 \\
\bottomrule
\end{tabular}
\end{table}

\begin{table}[!htbp]
\centering\caption{An exact-input copy baseline on the post-hoc graph-recoverable FLDx2-formal cohort (121 claims, 89 sources). Joint and Exact copy score partial-diagonal pairs; Full copy scores corresponding full diagonals. Rates are source-macro percentages. Copy replaces the second state with the first only when visible evidence and supplied graph inputs match exactly; malformed pairs remain failures. Its partial Joint equals first-position accuracy by construction: the second output reuses the first judgment.}
\label{tab:exact-view-copy}
\begin{tabular}{llrrr}
\toprule
Model & Condition & Joint & Exact copy & Full copy \\
\midrule
Qwen & NoGraph & 0.00 & 46.63 & 93.82 \\
Qwen & Similarity & 3.37 & 51.12 & 95.51 \\
Qwen & True R4 & 11.24 & 88.20 & 98.88 \\
Qwen & StaticSource & 1.12 & 67.42 & 94.38 \\
Llama & True R4 & 4.49 & 86.52 & 98.88 \\
Llama & NoGraph & 0.00 & 29.21 & 92.13 \\
\bottomrule
\end{tabular}

\end{table}

\Needspace{7\baselineskip}
\subsection{Endpoint capability probe and local prefix interventions}
\label{app:factorization}
\paragraph{Single-endpoint capability probe.}
The same Qwen/Llama True $R=4$ checkpoints receive one evidence view, its visible graph, and the original ordered claim list, predicting one state per claim with greedy native-vocabulary decoding. Claims within an endpoint remain autoregressive. Invalid completions count as errors; Table~\ref{tab:endpoint-factorization-controls} separately reports validity and routed-token accuracy. This fixed-checkpoint prompt/grammar probe is distinct from the trained endpoint-factorized interface in Section~\ref{sec:results-factorized}. Endpoints correct independently and in their original pair still fail on the diagonal: Joint is 14.06\%/5.00\% on Qwen's 74-claim/64-source and Llama's 65/60 subsets. These prediction-selected subsets furnish concrete cases of pairing-induced failure.

\begin{table}[!htbp]
\centering
\caption{Partial endpoint accuracy (source-macro \%) on graph-recoverable FLDx2-formal (121 claims/89 sources). True $R=4$.}
\label{tab:endpoint-factorization}
\setlength{\tabcolsep}{5pt}
\begin{tabular}{@{}lrrrrrr@{}}
\toprule
 & \multicolumn{2}{c}{Diagonal} & Independent & \multicolumn{3}{c}{First-state prefix} \\
\cmidrule(lr){2-3}\cmidrule(lr){4-4}\cmidrule(l){5-7}
Model & Pos. 1 & Pos. 2 & Strict & Free & Partial & Full \\
\midrule
Qwen & 88.20 & 15.73 & 67.98 & 16.29 & 12.92 & 82.58 \\
Llama & 86.52 & 10.11 & 59.55 & 10.11 & 5.06 & 72.47 \\
\bottomrule
\end{tabular}
\vspace{3pt}
\begin{minipage}{\linewidth}Endpoint scores, not Joint. Independent changes prompt/grammar; invalid outputs count as errors. Prefix columns score the second state with preceding outputs fixed, changing only the current first-state token to observed (Free), partial, or full. Partial/Full denote coverage states.\end{minipage}
\end{table}

\paragraph{Frozen representation probes.}
\label{app:revision-probes}
\par
The single-endpoint generation probe above measures native output capability. We also fit frozen linear probes to claim representations before and after propagation, $z_0$ and $z_R$, using only training endpoints and source-grouped cross-validation. Table~\ref{tab:revision-representation-probes} reports the class-balanced probe variant on each model's graph-recoverable partial endpoints where native generation fails at the diagonal second position. The full-endpoint control uses the primary diagnostic rather than these model-specific failure subsets and rules out an always-partial probe. The probe input is the complete propagated representation $z_R=z_0+\delta$, so its accuracy measures state information available after propagation. Source-trajectory interventions separately assess effects on native prediction.
\par

\begin{table}[!htbp]
\centering
\caption{Source-macro accuracy (\%) of frozen representation probes at the reference checkpoints. Failed partial subsets contain the stated claims/sources. The full-endpoint control contains 133 claim endpoints/97 sources in each model and is not restricted to failed partial endpoints.}
\label{tab:revision-representation-probes}
\begin{tabular}{lcccc}
\toprule
Model & Failed claims/sources & $z_0$ & $z_R$ & $z_R$, full control \\
\midrule
Qwen & 102/79 & 60.1 & 78.5 & 81.4 \\
Llama & 109/81 & 40.1 & 69.8 & 74.2 \\
\bottomrule
\end{tabular}\par
\end{table}

\paragraph{Natural failure in models trained without a graph branch.}
\label{app:revision-nograph-generation}
\par
NoGraph LoRA models are trained without graph-head injection. This comparison differs from zeroing the residual of an already trained graph model. On the primary diagnostic of 133 claims/97 sources, original-pair partial accuracy is 89.18\% for Qwen and 82.47\% for Llama, whereas partial-diagonal Joint is 0.00\% in both. The natural preservation failure therefore also occurs without graph injection. Appendix~\ref{app:revision-nograph-crossed} reports the corresponding conditional crossed-token effects.
\par

\paragraph{Additional model scales.}
\label{app:revision-model-scope}
\par
Table~\ref{tab:revision-model-scales} extends the primary diagnostic to the reference 14B and 30B-A3B checkpoints alongside the two main 8B models. The 30B-A3B model is an NF4-quantized mixture of experts with approximately 3B active parameters, rather than a dense 30B model. Its FLD multihop Joint is 90.82\%, compared with 77.04\% for matched StaticSource. These additional models extend the original training scope.
\par

\begin{table}[!htbp]
\centering
\caption{Primary partial-endpoint diagnostic at reference checkpoints (133 claims/97 sources). Accuracy columns are source-macro percentages. Diagonal scores use free generation. The token effect is forced-full minus forced-partial conditional second-state accuracy at a fixed remaining prefix, in percentage points, computed before rounding.}
\label{tab:revision-model-scales}
\begin{tabular}{lcccc}
\toprule
Model & Original & Diagonal first/second & Joint & Token effect \\
\midrule
Qwen3-8B & 94.33 & 82.47/14.95 & 11.34 & $+67.01$ \\
Llama-3.1-8B & 91.75 & 85.57/13.40 & 8.25 & $+63.40$ \\
Qwen3-14B-Base & 91.24 & 84.54/6.70 & 3.61 & $+69.59$ \\
Qwen3-30B-A3B-Base & 91.24 & 82.99/18.56 & 13.40 & $+59.79$ \\
\bottomrule
\end{tabular}\par
\end{table}

\par
All ten checkpoints exhibit partial-preservation failure and positive token effects: three seeds each for Qwen-8B, Llama-8B and Qwen-14B, and the single completed MoE checkpoint. The pattern thus recurs across the tested scales and families.
\par

\paragraph{Local single-token intervention and replay.}
At each second-state position, replay fixes the paired input and all earlier generated tokens, replacing only the current claim's first code with partial or full on its active polarity axis. Full diagonals are controls. Observed/partial/full/duplicate-observed prefixes share a four-item batch; duplicate shams agree, and all target positions are traceable. All 388 quartet completions per model match the preceding diagnostic. Qwen recoverable free-prefix accuracy is 16.29\%, versus 15.73\% in cached generation; Llama is 10.11\% in both. Intervention contrasts therefore use matched replay, unrestricted vocabulary argmax, and full-vocabulary probabilities. Label-assisted scores measure conditional second-state accuracy; free-running Joint scores both generated states. Paired-source intervals use 10,000 draws conditional on fixed checkpoints.

\begin{table}[!htbp]
\centering
\caption{Paired source contrasts on graph-recoverable partial endpoints (percentage points; 95\% percentile bootstrap intervals, 10,000 resamples). Checkpoints and sources are fixed.}
\label{tab:endpoint-prefix-contrasts}
\setlength{\tabcolsep}{6pt}
\begin{tabular}{@{}lrr@{}}
\toprule
Contrast & Qwen & Llama \\
\midrule
Independent $-$ diagonal position 2 & +52.25 [+40.45, +63.48] & +49.44 [+37.64, +60.67] \\
Correct partial prefix $-$ matched free & -3.37 [-7.30, -0.56] & -5.06 [-10.11, -0.56] \\
Counterfactual full $-$ partial prefix & +69.66 [+60.67, +78.09] & +67.42 [+58.43, +76.40] \\
Gold probability: full $-$ partial prefix & +66.07 [+58.18, +73.74] & +63.92 [+56.17, +71.48] \\
\bottomrule
\end{tabular}
\vspace{3pt}
\begin{minipage}{\linewidth}Intervals quantify source-sampling variation across the same 89 sources conditional on the fixed checkpoints. The independent contrast changes the prompt/grammar; prefix contrasts are local single-token interventions within the original paired grammar.\end{minipage}
\end{table}

\paragraph{Complete decoding controls.}
Tables~\ref{tab:endpoint-factorization-controls}--\ref{tab:endpoint-prefix-controls} retain both the full and graph-recoverable cohorts, both target states, completion validity, and full-vocabulary probabilities for the endpoint and prefix diagnostics.

\begin{table}[!htb]
\centering
\caption{Endpoint decoding controls (source-macro \%). All scores use the two existing True $R=4$ checkpoints without training. Full cohort: 133 claims/97 sources; graph-recoverable: 121 claims/89 sources.}
\label{tab:endpoint-factorization-controls}
\setlength{\tabcolsep}{3.8pt}
\begin{tabular}{@{}llrrrrrr@{}}
\toprule
Model & State & Original & Diag.\ 1 & Diag.\ 2 & Indep. & Valid & Routed \\
\midrule
\multicolumn{8}{l}{\textit{Full cohort}} \\
Qwen & Partial & 94.33 & 82.47 & 14.95 & 63.92 & 96.91 & 64.95 \\
Qwen & Full & 98.45 & 98.97 & 98.97 & 88.14 & 100.00 & 88.14 \\
Llama & Partial & 91.75 & 85.57 & 13.40 & 59.79 & 91.75 & 65.46 \\
Llama & Full & 97.42 & 98.97 & 98.45 & 80.41 & 90.72 & 89.69 \\
\midrule
\multicolumn{8}{l}{\textit{Graph-recoverable}} \\
Qwen & Partial & 94.94 & 88.20 & 15.73 & 67.98 & 96.63 & 69.10 \\
Qwen & Full & 98.31 & 98.88 & 98.88 & 88.20 & 100.00 & 88.20 \\
Llama & Partial & 91.01 & 86.52 & 10.11 & 59.55 & 91.01 & 65.17 \\
Llama & Full & 97.19 & 98.88 & 98.31 & 79.78 & 89.89 & 89.89 \\
\bottomrule
\end{tabular}
\vspace{3pt}
\begin{minipage}{\linewidth}Original measures the selected endpoint in its original pairing, not pairwise Joint. Indep. requires a valid complete single-view output; Valid is its format-validity rate. Routed scores the native full-vocabulary argmax at the claim's routed state position, irrespective of completion validity. Full-state controls also degrade under the independent prompt, which changes both the visible views and the trained output grammar. All diagnostic conditions share the FLD primary test cohort.\end{minipage}
\end{table}

\begin{table}[!htb]
\centering
\caption{Prefix intervention controls. Accuracy and gold-state probability (\%) use the full vocabulary. The intervention keeps the free-running prefix fixed except for the current first-state token; every selected claim is covered.}
\label{tab:endpoint-prefix-controls}
\setlength{\tabcolsep}{4pt}
\begin{tabular}{@{}llrrrrrr@{}}
\toprule
 &  & \multicolumn{3}{c}{Second-state accuracy} & \multicolumn{3}{c}{Gold-state probability} \\
\cmidrule(lr){3-5}\cmidrule(l){6-8}
Model & State & Free & Partial & Full & Free & Partial & Full \\
\midrule
\multicolumn{8}{l}{\textit{Full cohort}} \\
Qwen & Partial & 15.46 & 14.95 & 81.96 & 17.32 & 17.07 & 80.88 \\
Qwen & Full & 98.97 & 100.00 & 100.00 & 98.34 & 99.94 & 99.37 \\
Llama & Partial & 13.40 & 10.82 & 74.23 & 12.97 & 11.03 & 72.02 \\
Llama & Full & 98.45 & 100.00 & 99.48 & 97.41 & 99.99 & 98.44 \\
\midrule
\multicolumn{8}{l}{\textit{Graph-recoverable}} \\
Qwen & Partial & 16.29 & 12.92 & 82.58 & 17.82 & 15.07 & 81.13 \\
Qwen & Full & 98.88 & 100.00 & 100.00 & 98.22 & 99.93 & 99.35 \\
Llama & Partial & 10.11 & 5.06 & 72.47 & 10.26 & 5.98 & 69.90 \\
Llama & Full & 98.31 & 100.00 & 99.44 & 97.30 & 99.99 & 98.43 \\
\bottomrule
\end{tabular}
\vspace{3pt}
\begin{minipage}{\linewidth}Free is matched prefix replay, the appropriate numerical control for forced-prefix comparisons; Qwen's original diagonal second-state scores differ slightly from replay (Table~\ref{tab:endpoint-factorization-controls}). Partial/Full specify forced coverage with the endpoint's original polarity. For a partial endpoint, Full is deliberately incorrect. These label-assisted interventions are diagnostic, not deployment scores.\end{minipage}
\end{table}

\paragraph{Stable residual, changing decoder.}
The residual is bitwise identical across pairings (maximum difference zero), consistent with its view-local construction. Main hidden-state cosine similarity is 0.949/0.733; partial-minus-full margins fall from 13.78/16.73 to 0.73/1.61. Fixed residual margins of $-5.90/-9.52$ favor full; the decoder-margin shift reverses the combined preference. Individual branch projections use float32 and combined logits model precision; rounding can affect exact additivity. Observational decomposition is complemented by the removal intervention below.

\paragraph{Training-only transition reference.}
The empirical modal successor of a first partial code is full (215/215 for code 1; 512/512 for code 3). Full is also modal after full (575/888 for code 2; 2,220/2,860 for code 6). A first-code-only conditional-mode predictor emits full after either prefix, contrary to the observed partial recovery after a full prefix. Restricting counts to affected claims would require gold affectedness at inference. The relevant readout depends on the broader context, as the crossed interventions show.

\Needspace{7\baselineskip}
\subsection{Local residual intervention}
\label{app:readout-interventions}
We cross each observed/partial/full prefix with the learned residual versus zero at the current vocabulary head, holding the main hidden vector fixed within each prefix. Earlier outputs are not regenerated. NoGraph identity checks agree exactly because its residual is zero. Missing routes count as errors. Table~\ref{tab:local-prefix-residual} retains both target states and all graph-model outcomes; repeated NoGraph cells are omitted.

\begin{table}[!htbp]
\centering
\caption{Local prefix-by-residual readout controls (source-macro accuracy, \%). Primary has 133 partial/full target claims from 97 sources, extension A 246/189, and EB 33/33. These are fixed-prefix next-token judgments, not free-running Joint accuracy.}
\label{tab:local-prefix-residual}
\setlength{\tabcolsep}{3pt}
\begin{tabular}{@{}lllrrrrrr@{}}
\toprule
Model/arm & Cohort & Target & \multicolumn{2}{c}{Observed prefix} & \multicolumn{2}{c}{Partial prefix} & \multicolumn{2}{c}{Full prefix} \\
\cmidrule(lr){4-5}\cmidrule(lr){6-7}\cmidrule(l){8-9}
 & & & With & Zero & With & Zero & With & Zero \\
\midrule
\addlinespace[2pt]
Qwen True R4 & Primary & Partial & 15.46 & 37.11 & 14.95 & 34.54 & 81.96 & 94.33 \\
Qwen True R4 & Primary & Full & 98.97 & 0.00 & 100.00 & 37.63 & 100.00 & 0.00 \\
\addlinespace[2pt]
Qwen True R4 & Extension A & Partial & 15.87 & 26.46 & 29.37 & 18.52 & 74.60 & 90.21 \\
Qwen True R4 & Extension A & Full & 88.62 & 0.00 & 100.00 & 8.73 & 100.00 & 0.00 \\
\addlinespace[2pt]
Qwen True R2 & EB & Partial & 27.27 & 100.00 & 27.27 & 100.00 & 18.18 & 100.00 \\
Qwen True R2 & EB & Full & 100.00 & 6.06 & 100.00 & 0.00 & 100.00 & 6.06 \\
\addlinespace[2pt]
Llama True R4 & Primary & Partial & 13.40 & 49.48 & 10.82 & 44.85 & 74.23 & 96.91 \\
Llama True R4 & Primary & Full & 98.45 & 0.00 & 100.00 & 42.27 & 99.48 & 0.00 \\
\addlinespace[2pt]
Llama True R4 & Extension A & Partial & 11.38 & 46.30 & 11.11 & 45.77 & 67.99 & 97.88 \\
Llama True R4 & Extension A & Full & 91.53 & 0.00 & 100.00 & 25.66 & 100.00 & 0.00 \\
\addlinespace[2pt]
Llama True R2 & EB & Partial & 9.09 & 100.00 & 6.06 & 100.00 & 33.33 & 100.00 \\
Llama True R2 & EB & Full & 100.00 & 0.00 & 100.00 & 0.00 & 100.00 & 0.00 \\
\bottomrule
\end{tabular}
\end{table}

On primary FLD, removal improves observed-prefix partial accuracy (15.46 to 37.11\% Qwen; 13.40 to 49.48\% Llama) but destroys full accuracy (98.97/98.45\% to zero). Extension A repeats the direction; EB also gains partial accuracy while losing full accuracy. The residual's contribution depends on state and prefix. Unconditional removal trades partial recovery for full-state failure. Qwen EB $R=2$ has a negative local token-effect estimate, further locating the dissociation by configuration.

\FloatBarrier
\FloatBarrier
\Needspace{7\baselineskip}
\section{Crossed attribution and interface robustness}
\label{app:crossed}

\paragraph{Separating token, companion, and earlier history.}
For a fixed target endpoint, we cross three binary factors: companion evidence $C\in\{F,P\}$, the current claim's preceding state code $T\in\{F,P\}$, and the remaining generated prefix $H\in\{H_F,H_P\}$. Here $H_F$ and $H_P$ are the natural histories generated with full and partial companions, not gold labels assigned to a history. We replay each history across both companions and force only the current preceding state code. Target evidence, visible graph $\mathcal G_v$, output position, and graph residual remain fixed. The full-vocabulary argmax scores the second state. Replays with unchanged inputs and prefixes provide sham controls; full targets provide state controls. These local conditional judgments are distinct from free-running Joint accuracy.

Table~\ref{tab:crossed-attribution} reports all four partial-target token contrasts per checkpoint/cohort. All 32 FLD contrasts are positive (19.31--92.27 points), as are all eight EB $R=3$ contrasts. Each has a positive lower bound under a family-of-eight correction applied separately within each checkpoint/cohort. All bound result-file hashes pass verification and all selected FLD targets have routed outcomes.

\begin{table}[!htbp]
\centering
\caption{Crossed attribution on partial targets. Each entry is the full-minus-partial preceding-token effect on second-state accuracy (percentage points), holding target evidence, graph residual, companion $C$, and remaining history $H$ fixed. Remaining histories $H_F/H_P$ are naturally generated under full/partial companions; $C_F/C_P$ independently set the companion view. All entries have positive family-of-eight Bonferroni interval lower bounds (eight includes four full-target controls within each checkpoint/cohort); this is not joint correction across rows. Counts are eligible claims/sources.}
\label{tab:crossed-attribution}
\setlength{\tabcolsep}{4pt}
\begin{tabular}{llrrrrr}
\toprule
Dataset & Model/seed & $n$ & $H_F,C_F$ & $H_F,C_P$ & $H_P,C_F$ & $H_P,C_P$ \\
\midrule
Extension B & Qwen 42 & 242/189 & 79.63 & 75.13 & 53.97 & 47.88 \\
Primary & Qwen 42 & 133/97 & 81.44 & 82.99 & 67.01 & 67.53 \\
Extension B & Llama 42 & 242/189 & 91.53 & 91.27 & 67.99 & 62.96 \\
Primary & Llama 42 & 133/97 & 92.27 & 91.75 & 63.92 & 63.92 \\
Extension B & Qwen 43 & 242/189 & 77.25 & 75.93 & 54.76 & 48.94 \\
Primary & Qwen 43 & 133/97 & 80.41 & 80.41 & 54.64 & 47.94 \\
Extension B & Qwen 44 & 242/189 & 69.58 & 62.70 & 42.59 & 19.31 \\
Primary & Qwen 44 & 133/97 & 78.87 & 79.38 & 60.82 & 54.64 \\
EB & Qwen 42 & 33/33 & 69.70 & 54.55 & 75.76 & 36.36 \\
EB & Llama 42 & 33/33 & 36.36 & 30.30 & 42.42 & 36.36 \\
\bottomrule
\end{tabular}
\end{table}

\paragraph{Additional contextual paths.}
Companion evidence and earlier history contribute alongside the strong token effect. On extension B, Qwen seed~44 with $H_P$ has a companion contrast $C_F-C_P$ of $+11.11$ points $[6.35,16.14]$ under $T_F$, versus $-12.17$ $[-17.20,-7.41]$ under $T_P$. Their interaction is $+23.28$ $[16.40,30.69]$. With $C_P,T_F$ fixed, changing $H_P$ to $H_F$ yields $+30.95$ $[24.87,37.30]$. These are secondary pointwise 95\% source intervals. Across FLD conditions, companion contrasts range from $-12.17$ to $+11.11$ points and history contrasts from $-15.98$ to $+30.95$. Naturally generated first codes can also remain unchanged while second-state correctness changes: five Qwen claims and three Llama claims provide such counterexamples, spanning seven distinct sources in their union. Thus generated state, companion evidence, and earlier history jointly condition the readout.

\Needspace{7\baselineskip}
\paragraph{Prospective replication.}
Extension C keeps the four FLD checkpoints, eligibility rule, crossed protocol, and statistical family fixed before any predictions on the additional sources. All 16 primary point estimates are positive; 15 simultaneous intervals exclude zero (Table~\ref{tab:prospective-confirmation}). The Qwen-44 $H_P,C_P$ estimate is $+14.29$ points, ordinary 95\% interval $[-7.14,35.71]$, simultaneous interval $[-17.86,46.43]$. All 16 conditions and the original cohort enter the analysis. Full-target secondary effects are zero in 14 of 16 cells and $-3.57$ points in two Qwen-42 cells; these values describe observed fixed-checkpoint effects. All sham checks pass, and no primary routed response is missing.

\begin{table}[!htbp]
\centering
\caption{Prospective replication on 36 partial targets from 28 sources. Entries give the full-minus-partial preceding-token effect on second-state accuracy in percentage points, with approximate family-of-16 Bonferroni intervals from 100,000 paired-source bootstrap draws. All 16 estimates are positive; 15 intervals exclude zero. The final Qwen-44 interval spans zero, so 15 of 16 contrasts meet the predeclared simultaneous threshold. The checkpoints share the same 28 sources.}
\label{tab:prospective-confirmation}
\setlength{\tabcolsep}{6pt}
\begin{tabular}{lllr}
\toprule
Checkpoint & History & Companion & Effect [simultaneous 95\% interval] \\
\midrule
Qwen 42 & F & F & +69.64 [44.64, 91.07] \\
 & F & P & +67.86 [42.86, 89.29] \\
 & P & F & +50.00 [25.00, 75.00] \\
 & P & P & +39.29 [8.93, 67.86] \\
\addlinespace
Llama 42 & F & F & +85.71 [64.29, 100.00] \\
 & F & P & +92.86 [77.23, 100.00] \\
 & P & F & +58.93 [28.57, 85.71] \\
 & P & P & +53.57 [23.21, 80.36] \\
\addlinespace
Qwen 43 & F & F & +85.71 [64.29, 100.00] \\
 & F & P & +75.00 [50.00, 94.64] \\
 & P & F & +58.93 [33.93, 82.14] \\
 & P & P & +41.07 [10.71, 69.64] \\
\addlinespace
Qwen 44 & F & F & +75.00 [50.00, 94.64] \\
 & F & P & +66.07 [41.07, 89.29] \\
 & P & F & +39.29 [16.07, 64.29] \\
 & P & P & +14.29 [$-17.86$, 46.43] \\
\bottomrule
\end{tabular}
\end{table}

\paragraph{Configuration boundary on EntailmentBank.}
EB has 33 multihop targets from 33 sources. Both models have positive crossed token effects at $R=3$ (Table~\ref{tab:crossed-attribution}). At $R=2$, however, the local full-minus-partial token effect is $-9.09$ points $[-27.27,9.09]$ for Qwen and $+27.27$ $[12.12,42.42]$ for Llama. The corresponding fixed-checkpoint dynamic-minus-frozen-source M effects are $+6.06$ $[-9.09,21.21]$ and $+3.03$ $[-15.15,21.21]$; at $R=3$ their point estimates are $+69.70$ and $+81.82$. These are separately trained $R$ configurations. These results establish how the dissociation varies across neural round settings.

\Needspace{7\baselineskip}
\paragraph{Training-consistent interface changes.}
Table~\ref{tab:interface-controls} changes output order or code identity during both training and evaluation. Reversed order emits the after-state first and the before-state second; endpoint routing and supervision change consistently. The Qwen code permutation maps $c$ to $(c+4)\bmod9$ in instructions and targets and applies the inverse map in scoring. All runs start from the Base model and train for six epochs and 1,206 optimizer updates. Partial-diagonal failure persists with either change, while original multihop and full-diagonal accuracy remain high. These controls establish that partial-diagonal failure survives both digit reassignment and temporal-order reversal; the crossed experiments separately quantify token-intervention effects. Endpoint-factorized training retains both evidence views but separates generation histories and KV caches. This comparison measures the joint effect of separate histories, grammar, and objective.

\begin{table}[!htbp]
\centering
\caption{Training-consistent interface controls (seed 42, True $R=4$, six epochs and 1,206 updates). Reversing endpoint output order and consistently permuting digits preserve low partial-preservation accuracy despite high original multihop accuracy. Permutation maps $c$ to $(c+4)\bmod 9$ throughout instruction, supervision, and inverse scoring. Partial diagonal cohorts: 276 claims/174 sources and 543/361, respectively; original M: 135/98 and 250/194. These controls establish persistence of the failure; token interventions under permuted encoding are not evaluated.}
\label{tab:interface-controls}
\setlength{\tabcolsep}{3pt}
\begin{tabular}{llrrrrrr}
\toprule
 & & \multicolumn{3}{c}{Primary} & \multicolumn{3}{c}{Extension B} \\
\cmidrule(lr){3-5}\cmidrule(lr){6-8}
Model & Interface & M & Partial & Full & M & Partial & Full \\
\midrule
Qwen & Joint & 94.39 & 9.77 & 99.48 & 79.38 & 5.17 & 95.06 \\
Qwen & Reversed output order & 94.39 & 8.72 & 98.94 & 81.19 & 7.29 & 94.56 \\
Qwen & Consistent code permutation & 92.86 & 11.97 & 99.02 & 80.67 & 6.93 & 94.30 \\
Qwen & Endpoint-factorized & 90.31 & 46.74 & 99.02 & 72.42 & 26.13 & 94.83 \\
Llama & Joint & 91.84 & 10.25 & 99.39 & 81.70 & 6.28 & 92.24 \\
Llama & Reversed output order & 94.39 & 6.70 & 99.01 & 82.73 & 3.19 & 93.84 \\
Llama & Endpoint-factorized & 91.33 & 49.43 & 99.09 & 75.26 & 34.86 & 93.94 \\
\bottomrule
\end{tabular}
\end{table}

\paragraph{Preceding-label key/value intervention.}
\label{app:revision-label-kv}
\par
A complementary Qwen intervention replaces only preceding-label keys and values at selected decoder blocks while fixing target evidence and graph residual. The donor changes only the preceding label to full; only that position's key/value projection outputs are replaced. We report the 39 replay-consistent natural failures among 40 captured failures. Baseline and self-replacement both yield zero correct conditional second states. Table~\ref{tab:revision-label-kv} shows that replacing blocks 1--32 recovers more failures than replacing only the final four blocks. The block ranges have different sizes, and their effects need not add. Replacing all blocks recovers fewer cases than replacing blocks 1--32. These fixed-prefix predictions identify a label-context pathway for the conditional second-state judgment.
\par

\begin{table}[!htbp]
\centering
\caption{Qwen preceding-label K/V replacement on 39 replay-consistent natural failures. Counts give correct conditional second-state predictions among these 39 cases.}
\label{tab:revision-label-kv}
\begin{tabular}{lc}
\toprule
Patched blocks & Correct conditional second states \\
\midrule
Baseline / self-replacement & 0/39 \\
1--32 & 28/39 \\
33--36 & 3/39 \\
All blocks & 22/39 \\
\bottomrule
\end{tabular}\par
\end{table}

\paragraph{Label interventions with simultaneous support and opposition.}
\par
The\label{app:revision-conflict} synthetic nine-state training set contains all 81 ordered transitions. We test label sensitivity when both support and opposition are present, using synthetic evidence views rather than the FLD N1/N2 edits. Codes 4, 5, 7 and 8 denote (partial, partial), (partial, full), (full, partial) and (full, full) support/opposition coverage. Each intervention replaces one preceding code while holding target evidence, graph residual and the rest of the prefix fixed. Table~\ref{tab:revision-conflict-label} reports source-macro conditional second-state accuracy with the correct and incorrect preceding codes. The cohorts contain 576 diagonal targets and 96 non-identical preservation pairs. In each cohort, all four primary contrasts exclude zero under the saved 98.75\% source-bootstrap intervals, adjusted for the four-comparison family. Replay agrees with original generation on 671/672 target predictions. This measures execution agreement, not accuracy.
\par

\begin{table}[!htbp]
\centering
\caption{Conditional second-state accuracy (\%) for synthetic conflict states. Each entry changes the preceding code from correct to incorrect while retaining the target's warranted state.}
\label{tab:revision-conflict-label}
\begin{tabular}{lcc}
\toprule
Preceding-code change & Diagonal & Non-identical preservation \\
\midrule
$4\to7$, support & $78.65\to30.05$ & $87.72\to22.81$ \\
$4\to5$, opposition & $78.65\to30.20$ & $87.72\to23.68$ \\
$5\to8$, support & $92.72\to20.27$ & $100.00\to28.82$ \\
$7\to8$, opposition & $89.31\to11.73$ & $81.25\to5.21$ \\
\bottomrule
\end{tabular}\par
\end{table}

\par
Incorrect prefixes reduce accuracy on non-identical views by 64.04--76.04 percentage points. Their direction differs from the original partial diagnostic, where an incorrect full prefix can rescue a partial prediction. A separate free-generation analysis of 432 conflict-partial endpoints from 111 sources gives 42.90\% accuracy in original pairs, 44.64\% at the diagonal first position and 44.51\% at the diagonal second position. These targets share the synthetic evaluation pool with the interventions and coverage analyses. At this reference checkpoint, synthetic conflict states exhibit causal label sensitivity alongside comparable first- and second-position free-generation accuracies.
\par

\paragraph{Crossed label effects without graph injection.}
\label{app:revision-nograph-crossed}
\par
The separately trained NoGraph models also retain a causal label effect. With full companion evidence and full-companion natural history, forcing full rather than partial increases conditional second-state accuracy by 90.21 percentage points for Qwen and 83.51 for Llama on the complete primary cohort (133 claims/97 sources). Extension B gives 73.94 points for Qwen on 241 paired-defined claims/188 sources and 74.87 for Llama on 242/189. One Qwen target is undefined and is not zero-imputed. These conditional effects complement the free-generation failures in Appendix~\ref{app:revision-nograph-generation}. Both phenomena occur without graph-head injection. The controlled architecture permits separate interventions on evidence and generated context.
\par

\FloatBarrier
\FloatBarrier
\Needspace{7\baselineskip}
\section{Training-distribution and repair controls}
\label{app:core-followup}

\paragraph{Matched evaluation and scope.}
The FLD training controls start from Base and train six epochs/1,206 steps. Partial10/Full10 replace the same 321 of 3,209 pairs; Partial1/Full1 replace the same 32. The controls match replaced rows and optimizer updates; state marginals, token counts, and compute vary with the replacement content. Independent is a trained single-view interface, distinct from the fixed-checkpoint probe in Appendix~\ref{app:factorization}; it changes the available evidence context and output grammar. Table~\ref{tab:coverage-cost} uses matched quartet replays on the source-disjoint primary test; these can differ from canonical batch scores in Table~\ref{tab:seeds}.

\begin{table}[!htb]
\centering
\caption{Qwen FLD training controls. All entries are percentages. Partial and code 0 (no coverage) are source-macro diagonal Joint scores over 276 endpoint observations/174 sources and 410/257, respectively; Balanced weights the five observed states equally. Both scopes include endpoints beyond the multihop cohort.}
\label{tab:coverage-cost}
\setlength{\tabcolsep}{4pt}
\begin{tabular}{llrrrrrr}
\toprule
Graph & Training & A & P & M & Partial & Code 0 & Balanced \\
\midrule
NoGraph & Original replay & 91.63 & 94.77 & 88.78 & 0.00 & 92.41 & 56.00 \\
NoGraph & Partial10 & 84.94 & 94.04 & 77.55 & 69.64 & 6.23 & 53.68 \\
NoGraph & Full10 & 86.14 & 95.63 & 77.04 & 0.00 & 89.11 & 57.20 \\
NoGraph & Independent & 56.56 & 87.29 & 61.73 & 49.14 & 84.44 & 74.09 \\
\midrule
True $R=4$ & Original replay & 95.78 & 99.06 & 94.39 & 9.77 & 96.89 & 62.24 \\
True $R=4$ & Partial10 & 91.03 & 98.79 & 84.69 & 79.12 & 7.20 & 69.98 \\
True $R=4$ & Full10 & 91.77 & 98.96 & 81.63 & 9.39 & 98.05 & 61.95 \\
True $R=4$ & Partial1 & 95.72 & 98.61 & 90.82 & 44.35 & 95.72 & 76.78 \\
True $R=4$ & Full1 & 95.92 & 98.98 & 91.33 & 7.38 & 97.67 & 61.62 \\
True $R=4$ & Independent & 70.15 & 94.12 & 81.63 & 64.46 & 88.33 & 82.35 \\
\bottomrule
\end{tabular}
\end{table}

\Needspace{7\baselineskip}
\paragraph{Separating total regression from composition-specific errors.}
Partial10 raises partial preservation by 69.35 points but lowers A/M by 4.75/9.69. Full10 also lowers A/M by 4.02/12.76. Partial10-minus-Full10 is $-0.74$ A [$-3.82$,2.21] and +3.06 M [$-2.04$,8.67]. Both replacement controls incur A/M regression; their direct contrasts span zero. The state-specific analysis below identifies the distinctive Partial10 cost (Table~\ref{tab:repair-cost-contrasts}).

\begin{table}[!htb]
\centering
\caption{Matched replacement contrasts, percentage points with pointwise paired-source 95\% intervals at seed 42. Identical evaluation batches and source weights are used in each contrast. Partial/Full replacements match rows and updates, but not state marginals or text budgets.}
\label{tab:repair-cost-contrasts}
\setlength{\tabcolsep}{5pt}
\begin{tabular}{llrr}
\toprule
Graph & Metric & Partial10 $-$ Full10 & Full10 $-$ Original \\
\midrule
True $R=4$ & A & $-0.74$ [$-3.82$, 2.21] & $-4.02$ [$-6.76$, $-1.34$] \\
 & M & $+3.06$ [$-2.04$, 8.67] & $-12.76$ [$-19.39$, $-6.63$] \\
 & Code 0 & $-90.86$ [$-94.16$, $-87.35$] & $+1.17$ [$-0.78$, 3.31] \\
\midrule
NoGraph & A & $-1.20$ [$-5.49$, 3.15] & $-5.49$ [$-9.10$, $-2.14$] \\
 & M & $+0.51$ [$-7.14$, 8.16] & $-11.73$ [$-20.41$, $-3.06$] \\
 & Code 0 & $-82.88$ [$-88.13$, $-77.43$] & $-3.31$ [$-6.23$, $-0.58$] \\
\bottomrule
\end{tabular}
\end{table}

\paragraph{The state-specific error flow.}
Partial10 emits partial/partial for 389 of 410 no-coverage endpoint observations (218 code-1, 171 code-3 pairs), leaving 21 correct versus 399 originally and 404 under Full10. These micro counts differ from source-macro scores. Code-0 training endpoints actually increase from 1,942 to 1,984, and code-0-preserving claims from 715 to 757. Both ten-percent controls reduce affected claims from 1,928 to 1,387, but only Partial10 adds 499 partial-preserving claims. The collapse is state redistribution, not merely removal of no-coverage labels.

\paragraph{Dosage separates improvement from collapse.}
Partial1 reaches 44.35\% partial Joint, 95.72\% Code 0, and 76.78\% balanced accuracy. Its partial gain over Full1 is +36.97 points [30.27,43.68]. Relative to original, A changes by $-0.07$ [$-2.34$,2.34], M by $-3.57$ [$-8.16$,0.51], and Code 0 by $-1.17$ [$-3.50$,0.97]. Lower-dose augmentation therefore improves the preservation--revision tradeoff, with the measured residual costs reported above. Intervals use 10,000 paired-source draws, fixed seed 42, without family correction or training-seed uncertainty.

\paragraph{A depth-associated boundary within EntailmentBank.}
All-endpoint partial-diagonal accuracy is 92.47\%/91.67\% (Qwen/Llama), masking the multihop deficit in Table~\ref{tab:eb-boundary}. Depth is assigned from the original revision; the 188 non-M observations/186 sources and 33 M/33 sources can overlap in source membership. These strata measure the association with registered depth at fixed checkpoints.

\begin{table}[!htbp]
\centering
\caption{EB partial diagonal Joint with explicit micro denominators. Non-M denotes targets outside the original multihop affected subset. These micro values are separate from the all-endpoint source-macro averages.}
\label{tab:eb-boundary}
\begin{tabular}{llrr}
\toprule
Model & Condition & Non-M partial & M partial \\
\midrule
Qwen & NoGraph & 3/188 (1.60\%) & 0/33 (0.00\%) \\
Qwen & True $R=2$ & 185/188 (98.40\%) & 8/33 (24.24\%) \\
Llama & NoGraph & 3/188 (1.60\%) & 1/33 (3.03\%) \\
Llama & True $R=2$ & 188/188 (100.00\%) & 2/33 (6.06\%) \\
\bottomrule
\end{tabular}
\end{table}

\Needspace{7\baselineskip}
\paragraph{The failure extends to non-identical inputs.}
One companion view receives a duplicate existing fact under a new identifier, without changing proof groups or target coverage. We test both directions on the same 133 partial targets/97 sources (Table~\ref{tab:redundant-preservation}). A four-row batch contains the diagonal, both directions, and a duplicate diagonal; duplicate predictions agree. Each contrast uses its matched batch. The perturbation tests robustness to redundant facts.

\begin{table}[!htbp]
\centering
\caption{FLD partial preservation under redundant-fact perturbations. Source-macro Joint (\%); identical 133-target/97-source cohort in all columns. Directions 1 and 2 reverse the before/after assignment of the perturbed pair.}
\label{tab:redundant-preservation}
\begin{tabular}{llrrr}
\toprule
Model & Condition & Matched diagonal & Direction 1 & Direction 2 \\
\midrule
Qwen & NoGraph original & 0.00 & 0.00 & 1.03 \\
Qwen & NoGraph Partial10 & 86.08 & 4.64 & 10.31 \\
Qwen & NoGraph Full10 & 0.00 & 0.00 & 0.00 \\
Qwen & True original & 11.34 & 11.34 & 12.89 \\
Qwen & True Partial10 & 93.30 & 56.19 & 58.25 \\
Qwen & True Full10 & 4.64 & 4.12 & 4.12 \\
Llama & NoGraph Partial10 & 90.21 & 64.43 & 61.86 \\
Llama & NoGraph Full10 & 0.00 & 0.00 & 0.00 \\
\bottomrule
\end{tabular}
\end{table}

Partial10 improves preservation across both non-identical directions, extending the benefit beyond exact duplication.

\paragraph{Factorized readout: gains beyond exact copying.}
Endpoint-factorized training retains both evidence views but separates generation histories and KV caches; Independent instead uses a single view. The comparison measures the joint effect of separate histories, grammar, and objective at matched epochs and updates; token and compute budgets vary by interface. Table~\ref{tab:readout-three-seed} separates graph-recoverable 121/89 from all-partial 276/174 cohorts. All-partial diagonal Joint averages 45.27\%, versus Exact-View Copy 44.64\% (difference 0.64 points [$-2.14$,3.54]). On non-identical inputs, factorization improves 11.45\% to 45.23\% (+33.78 [28.30,39.29]), where copying is inactive. These intervals resample shared sources jointly across fixed seeds and average seed effects, preserving dependence across seed--source cells. Original A/P/M losses remain explicit. Non-identical scores here use all partial endpoints, unlike the restricted cohort in Table~\ref{tab:redundant-preservation}.

\begin{table}[!htbp]
\centering
\setlength{\tabcolsep}{3pt}
\caption{Qwen FLD readout across all three seeds on the same primary test. Source-macro Joint (\%). J/F: joint/endpoint-factorized; means and sample SDs describe training runs. Recoverable: 121 claims/89 sources. All-partial: 276 endpoints/174 sources; non-identical averages both perturbation directions. A/P/M: 384/705/135 claims and 249/384/98 sources, with matched quartet replays.}
\label{tab:readout-three-seed}
\begin{tabular}{lrrrrr}
\toprule
Metric & \shortstack{Joint\\mean $\pm$ SD} & \shortstack{Factorized\\mean $\pm$ SD} & Seed 42 J/F & Seed 43 J/F & Seed 44 J/F \\
\midrule
\multicolumn{6}{l}{\textit{Graph-recoverable cohort}} \\
Original & $92.32\!\pm\!3.19$ & $89.70\!\pm\!2.88$ & 94.94/90.45 & 93.26/92.13 & 88.76/86.52 \\
Partial diagonal & $15.36\!\pm\!7.14$ & $90.64\!\pm\!1.72$ & 11.24/92.13 & 23.60/91.01 & 11.24/88.76 \\
Full diagonal & $97.94\!\pm\!0.86$ & $98.31\!\pm\!0.00$ & 98.88/98.31 & 97.75/98.31 & 97.19/98.31 \\
\midrule
\multicolumn{6}{l}{\textit{Original task and all-partial endpoints}} \\
A & $95.74\!\pm\!0.74$ & $93.82\!\pm\!0.48$ & 95.78/93.51 & 96.45/94.38 & 94.98/93.57 \\
P & $98.81\!\pm\!0.37$ & $98.13\!\pm\!0.16$ & 99.06/97.95 & 98.39/98.27 & 98.98/98.16 \\
M & $92.18\!\pm\!3.40$ & $89.46\!\pm\!2.41$ & 94.39/90.31 & 93.88/91.33 & 88.27/86.73 \\
Partial diagonal & $11.97\!\pm\!3.90$ & $45.27\!\pm\!1.78$ & 9.77/46.74 & 16.48/45.79 & 9.67/43.30 \\
Non-identical & $11.45\!\pm\!3.70$ & $45.23\!\pm\!1.26$ & 9.53/46.07 & 15.71/45.83 & 9.10/43.77 \\
\bottomrule
\end{tabular}
\end{table}

\paragraph{Matched label visibility and differing-premise preservation.}
\label{app:revision-visibility}
\par
Shared and Masked use identical training pairs, paired output grammar, targets, loss weights, updates and main-decoder forward-token budgets. Both use state-by-state prefix recomputation during training and inference. When predicting one temporal endpoint, Masked replaces the other endpoint's already generated state codes with a fixed non-state token. Both evidence views and the current endpoint's own history remain available. Neither arm adds partial$\to$partial training. Original Joint uses full-sequence training and cached decoding, making Shared the matched comparator for Masked.
\par

\par
N1 pairs views missing different necessary premises while both warranted states remain partial (740 pairs/174 sources). For example, if a complete justification requires $a$ and $b$, one view lacks $a$ and the other lacks $b$. Deduplication does not make these inputs identical. N2 deletes an irrelevant fact, and N2:partial contains the partial-preserving subset (330 pairs/103 sources). These development tests edit original FLD evaluation cases whose sources are held out from training. They differ from the redundant-fact perturbations in Table~\ref{tab:redundant-preservation}. Joint requires both endpoint states to be correct. A/P/M retain the original FLD task and source-macro aggregation.
\par

\begin{table}[htbp]
\centering
\begingroup
\caption{Qwen3-8B reference-checkpoint label-visibility comparison on N1 (740 pairs/174 sources). Entries are source-macro Joint percentages. Shared inference rows use the same weights; Masked is separately trained.}
\label{tab:revision-visibility}
\begin{tabular}{llr}
\toprule
Training & Inference & N1 Joint \\
\midrule
Shared & Labels visible & 4.92 \\
Shared & Labels replaced & 54.64 \\
Masked & Labels replaced & 65.63 \\
\bottomrule
\end{tabular}\par
\endgroup
\end{table}

\par
At fixed Shared weights, inference-only replacement increases N1 by 49.71 pp. Separately trained Masked increases it by 60.70 pp (Table~\ref{tab:revision-visibility}), with both differences calculated from unrounded scores. Inference-only replacement also produces 36.13\% invalid development outputs, counted as errors, and a 33.35 pp original-task P loss. This frozen-weight diagnostic differs from training with masked labels, the remedy evaluated below.
\par

\paragraph{Three-seed method comparison.}
\label{app:revision-methods}
\par
Table~\ref{tab:revision-methods} compares six methods across three Qwen3-8B seeds. N1 increases from 8.37\% for Shared to 59.67\% for Masked, with gains of +60.70/+49.53/+43.67 pp. The mean gain is +51.30 pp, with a paired-source 95\% interval of [46.18,56.26] pp conditional on these checkpoints, not training randomness. Relative to Shared, Masked incurs A/P/M costs of 2.03/0.10/3.91 pp. Its N1 mean is similar to Factorized's, with larger M costs. The matched comparison isolates label visibility within the paired format. Partial1 largely retains original-task accuracy. Adding it to Factorized improves N2:partial by 11.77 pp on average, with a gain in every seed.
\par

\begin{table}[htbp]
\centering
\begingroup
\caption{Three-seed Qwen3-8B source-macro Joint means (\%). N1 has 740 pairs/174 sources; N2:partial has 330/103. Diag. covers all partial endpoints (276 observations/174 sources), not only the graph-recoverable cohort. A/P/M use the original FLD task.}
\label{tab:revision-methods}
\begin{tabular}{lrrrrrr}
\toprule
Method & N1 & N2:partial & Diag. & A & P & M \\
\midrule
Original Joint & 15.09 & 8.09 & 11.97 & 95.74 & 98.81 & 92.18 \\
Partial1 & 40.57 & 33.08 & 46.58 & 95.65 & 98.65 & 92.01 \\
Factorized & 59.79 & 25.68 & 45.27 & 93.82 & 98.13 & 89.46 \\
Partial1 + Factorized & 62.43 & 37.45 & 49.58 & 94.00 & 98.33 & 91.33 \\
Shared & 8.37 & 6.20 & 6.77 & 95.76 & 98.46 & 92.35 \\
Masked & 59.67 & 27.71 & 41.16 & 93.73 & 98.36 & 88.44 \\
\bottomrule
\end{tabular}\par
\endgroup
\end{table}

\paragraph{Preservation and necessary updates under copying rules.}
\label{app:revision-rules}
\par
The rules in Table~\ref{tab:revision-rules} operate on the same Shared outputs without gold labels or preservation flags. Masked applies no copying rule. Exact or canonicalized copying does not trigger on N1. Copying whenever the first prediction is partial nearly matches Masked's N1, but Masked retains 26.17 pp more A and 37.75 pp more M accuracy (differences from displayed scores). The ancestor-structure rule is stronger on N2:partial and retains Shared's A/M. These methods make different trade-offs between N1/N2 preservation and original-task revision. On identical inputs, Exact-View Copy on Original Joint scores 46.07\%, versus 40.23\% for Masked. That comparison uses different trained checkpoints rather than the matched Shared/Masked pair.
\par

\begin{table}[htbp]
\centering
\begingroup
\caption{Reference-checkpoint Qwen3-8B source-macro Joint (\%). N1/N2:partial are the same development cohorts as Table~\ref{tab:revision-methods}; A/M use the original task. These are not three-seed means.}
\label{tab:revision-rules}
\begin{tabular}{lrrrr}
\toprule
Policy & N1 & N2:partial & A & M \\
\midrule
Shared: exact/canonicalized copy & 4.92 & 3.20 & 94.78 & 91.33 \\
Always copy & 65.23 & 34.56 & 0.00 & 0.00 \\
Copy if first prediction is partial & 65.23 & 34.56 & 66.20 & 47.45 \\
Copy if ancestor structure is equal & 35.20 & 34.56 & 94.78 & 91.33 \\
Masked & 65.63 & 21.87 & 92.37 & 85.20 \\
\bottomrule
\end{tabular}\par
\endgroup
\end{table}

\paragraph{Runtime per complete endpoint pair.}
\label{app:revision-runtime}
\par
We measure runtime on three exclusively held A800s, using BF16, batch size one, 100 fixed pairs and three checkpoints per method. Loading and warm-up are excluded. Table~\ref{tab:revision-runtime} averages per-checkpoint median/p95 latencies for complete endpoint pairs, including both calls for factorized methods. Shared and Masked use the same prefix-recomputation implementation. Replacing labels adds no observed latency over matched Shared in this benchmark. Both take about 1.6 times cached Joint latency, and Factorized takes about 1.66 times. Each decoding call includes multiple forward passes.
\par

\begin{table}[htbp]
\centering
\begingroup
\caption{Qwen3-8B cost per complete endpoint pair, averaged across three checkpoints per method. Latency columns are means of checkpoint medians/p95s (seconds); memory is peak reserved GiB. Factorized methods include both decoding calls.}
\label{tab:revision-runtime}
\begin{tabular}{lrrrr}
\toprule
Method & Calls & Median & p95 & Peak GiB \\
\midrule
Joint & 1 & 2.491 & 4.882 & 17.33 \\
Partial1 & 1 & 2.496 & 4.855 & 17.33 \\
Factorized & 2 & 4.132 & 8.066 & 17.33 \\
Partial1 + Factorized & 2 & 4.130 & 8.079 & 17.33 \\
Shared & 1 & 3.994 & 10.840 & 17.46 \\
Masked & 1 & 3.985 & 10.751 & 17.46 \\
\bottomrule
\end{tabular}\par
\endgroup
\end{table}

\paragraph{Complete transition coverage.}
\label{app:revision-coverage}
\par
For Qwen3-8B-Base (True $R=4$), cover81 replaces 1,152 of 3,209 training pairs with logically checked two-chain FLD composites: 64 for each of nine unchanged-state transitions and eight for each of 72 changing transitions. The other 2,057 pairs and \texttt{cXXXX=before,after} grammar are unchanged. Training-token volume rises by 10.79\%, so the comparison evaluates this augmented-coverage scheme rather than an isolated change in coverage.
\par

\par
On the original graph-recoverable partial cohort (121 claims/89 sources), cover81 scores 87.08\% partial accuracy in original pairs and 82.58\%/50.00\% at the diagonal first/second positions. Diagonal Joint reaches 49.44\%, up from 11.24\% in the original model. Forcing partial/full preceding codes gives 53.93\%/75.28\% conditional second-state accuracy, a +21.35 pp label effect. Expanded transition coverage mitigates preservation failure while label dependence remains.
\par

\paragraph{Withholding the 3$\to$3 composition.}
\label{app:revision-loo33}
\par
Code 3 denotes partial support with no opposition. loo33 replaces cover81's 64 pairs whose final claim has transition 3$\to$3 with other diagonal composites, adding eight pairs to each of the other eight diagonal transitions. Across all claim positions, 3$\to$3 counts fall from 102 to zero, including 38 non-hypothesis claims. Code 3 remains in other transitions. Whole pairs, including their intermediate labels, are replaced. Both conditions retain 3,209 pairs, six epochs and 1,206 updates. Code 1 shows no comparable decline, but its diagonal training frequency also increases, so it is not an unchanged-frequency control.
\par

\begin{table}[htbp]
\centering
\begingroup
\caption{Code-3 diagonal Joint (\%) for reference Qwen3-8B cover81 and loo33 checkpoints. Each row uses the same eligible targets for both models and hierarchical source-macro aggregation. Both cohorts include intermediate claims and differ from the graph-recoverable partial cohort. Observation counts are not accuracy denominators for micro averaging.}
\label{tab:revision-loo33}
\begin{tabular}{lrrr}
\toprule
All-claim evaluation & Observations/sources & cover81 & loo33 \\
\midrule
Original FLD & 191/127 & 26.64 & 2.76 \\
Synthetic nine-state & 618/103 & 30.02 & 2.98 \\
\bottomrule
\end{tabular}\par
\endgroup
\end{table}

\par
Withholding 3$\to$3 sharply reduces its preservation in both rows of Table~\ref{tab:revision-loo33}. Scores average diagnostic variants within claims, claims within pairs, pairs within sources, then sources equally, rather than dividing correct predictions by observations. Both evaluations test the same missing composition on different target cohorts. The synthetic nine-state set serves as a complementary development diagnostic.
\par

\paragraph{Label dependence after preservation augmentation.}
\label{app:revision-augmentation}
\par
We apply the single-token intervention to Full10, Full1, Partial10 and Partial1, fixing target evidence, graph residual and the remaining prefix (Table~\ref{tab:revision-augmentation}). The original effect is +67.01 pp. Both Full controls retain large positive effects, while Partial10 reverses the direction. Partial1's diagonal effect is not distinguishable from zero, but the same checkpoint retains +53.61 pp under full companion evidence and full history. Improved diagonal preservation therefore need not eliminate label dependence in other contexts.
\par

\begin{table}[htbp]
\centering
\begingroup
\caption{Reference Qwen3-8B augmentation checkpoints on the primary 133-claim/97-source diagnostic. Joint evaluates both freely generated states; forced-prefix columns give conditional second-state accuracy (\%), using source-macro aggregation. The effect is full minus partial in pp, calculated from unrounded scores.}
\label{tab:revision-augmentation}
\begin{tabular}{lrrrr}
\toprule
Training & Diagonal Joint & Forced partial & Forced full & Effect (pp) \\
\midrule
Full10 & 4.64 & 6.19 & 48.45 & +42.27 \\
Full1 & 6.70 & 9.79 & 81.96 & +72.16 \\
Partial10 & 93.30 & 100.00 & 20.10 & $-79.90$ \\
Partial1 & 71.65 & 79.90 & 75.26 & $-4.64$ \\
\bottomrule
\end{tabular}\par
\endgroup
\end{table}

\par
Table~\ref{tab:coverage-cost} reports the original-task and broad-cohort costs. The all-partial and code-0 evaluations contain 276 observations/174 sources and 410/257, respectively, rather than the 133-claim diagnostic above. Partial10 reaches 79.12\% all-partial preservation but only 7.20\% code-0 preservation, emitting partial/partial on 389/410 no-coverage endpoints. Its M regression is not specific to the reversed token effect: M falls from 94.39\% to 84.69\% with Partial10 and to 81.63\% with Full10. Partial1 instead retains 95.72\% code-0 and 95.72\% affected-claim accuracy, with 44.35\% all-partial preservation. These dose and intervention results show that improved preservation can coexist with label dependence.
\par

\FloatBarrier
\Needspace{7\baselineskip}
\section{Structure robustness}
\Needspace{7\baselineskip}
\subsection{Deterministic visible-graph reference}
\label{app:symbolic}

\begin{table}[!htbp]
\centering
\caption{Deterministic replay of view-visible $\mathcal G_v$ filtered from registered gold $\mathcal H$. Source-macro evaluation percentages. This baseline iterates to a fixed point; neural propagation uses a fixed round budget $R$.}
\label{tab:symbolic}
\setlength{\tabcolsep}{4pt}
\begin{tabular}{lrrr}
\toprule
Dataset & $A$ & $P$ & $M$ \\
\midrule
EntailmentBank & 8.60 & 100.00 & 96.97 \\
FLDx2-formal & 55.29 & 100.00 & 90.31 \\
SciFact & 87.15 & 100.00 & N/A \\
\bottomrule
\end{tabular}
\vspace{3pt}
\begin{minipage}{\linewidth}No training or text encoder. Groups omitted from $\mathcal G_v$ remain absent; targets retain the scope of $\mathcal H$. This reference measures recovery from the supplied structural information.\end{minipage}
\end{table}

This evaluator replays only $\mathcal G_v$ and is scored against targets defined over $\mathcal H$. Claim coverage starts at none and visible evidence at full. A visible group contributes full if all premises are full, partial if some coverage remains but is incomplete, and none otherwise; target coverage takes the maximum separately by polarity. Claim premises inherit positive coverage, as in the registered contract. Updates continue to a fixed point, independently for each view. The algorithm does not receive gold states, the opposite view's evidence, propagation-depth annotations, or hidden incomplete edges. Target/audit-field replacement, sidecar metadata replacement, and opposite-view replacement leave its predictions unchanged; its replay agrees with the reference coverage implementation given the same visible groups on all evaluated views.

\FloatBarrier

\Needspace{7\baselineskip}
\subsection{Propagation and readout under predicted graphs}
\label{app:predicted}

\paragraph{Learned structure and supervision.}
A separate Qwen3-8B-Base graph predictor learns registered premise groups and polarities from training sources (three epochs, learning rate $10^{-4}$, effective batch size 16, seed 42). The graph-prediction pipeline uses two source-disjoint cross-fit folds; its predictor fitted to all training sources supplies the source-disjoint test graphs. Thus ``cross-fitted predicted graphs'' describes the pipeline: test sources never enter predictor fitting. Its test prompt contains supplied evidence and claim identifiers/text, without state labels, gold evidence counts, or before/after roles. Parsing enforces identifier validity and removes malformed groups, self-loops, and duplicates; cycles and semantic graph errors remain possible. Gold graphs supervise predictor training, but are not inputs to the predicted-graph inference arm. Evidence views and claim segmentation remain supplied.

\paragraph{Matched fixed-checkpoint protocol.}
We reuse the main gold-trained Qwen $R=4$, seed-42, epoch-6 consumer, replacing view-visible gold groups $\mathcal G_v$ with predicted groups. Both graph arms use the same 133 partial/full multihop claims from 97 sources, selected from annotations independently of predictions, rather than the full 135-claim/98-source M scope. Each original view's graph follows it under reversal and duplication. Original, reversed, and diagonal inputs use matched quartet batches on the same device. Source freezing retains the checkpoint and target updates. Prefix interventions change only the current claim's first state code while retaining earlier generated tokens and the target evidence. All 133 targets in each arm are traceable; duplicate-prefix shams agree. Conditional vocabulary argmax is distinct from free-running Joint. Numerical replay differences are recorded without outcome filtering.

\begin{table}[!htbp]
\centering
\caption{Predicted-graph robustness of the fixed gold-trained Qwen $R=4$ checkpoint (seed 42). Same 133 claims/97 sources and matched quartet batches throughout. Source-macro percentages over the full partial/full cohort.}
\label{tab:predicted-guard}
\begin{tabular}{lrr}
\toprule
Outcome & Gold graph & Predicted graph \\
\midrule
Original Joint & 94.33 & 82.99 \\
Source-frozen original Joint & 52.06 & 50.52 \\
Dynamic minus frozen (pp) & 42.27 & 32.47 \\
Partial diagonal: position 1 & 82.47 & 75.26 \\
Partial diagonal: position 2 & 14.95 & 13.92 \\
Partial diagonal: Joint & 11.34 & 12.37 \\
Full diagonal: Joint & 98.97 & 92.27 \\
Partial target: force partial & 14.95 & 14.95 \\
Partial target: force full & 81.96 & 70.62 \\
Full target: force partial & 100.00 & 99.48 \\
Full target: force full & 100.00 & 93.81 \\
\bottomrule
\end{tabular}
\end{table}

\paragraph{Attenuation without removal of the dissociation.}
Replacing gold with predicted graphs reduces original Joint from 94.33\% to 82.99\%, but the dynamic-minus-frozen-source gain remains 32.47 points (versus 42.27 with gold). Partial-diagonal Joint remains low at 12.37\%, with first/second accuracy 75.26\%/13.92\%; the full diagonal reaches 92.27\%. For partial targets, the full-minus-partial preceding-token effect is 55.67 points [46.39,64.43], compared with 67.01 [58.25,75.26] under gold graphs. These are pointwise 95\% paired-source intervals from 10,000 resamples, conditional on the fixed checkpoint. The full-target effect also changes: forcing full rather than partial reduces full accuracy by 5.67 points [$-10.82$,$-1.55$] with predicted graphs, versus zero with gold. The dissociation survives graph errors, with attenuated effects and a measurable full-state cost. This matched graph swap isolates inference-time structure quality within the gold-trained Qwen $R=4$ checkpoint on the primary cohort.

\paragraph{Consumers trained on predicted graphs.}
\label{app:revision-predicted-consumers}
\par
The preceding graph-swap experiment holds a gold-graph-trained consumer fixed. We also train Qwen and Llama consumers on predicted graphs, using 3,209 training pairs and 1,206 updates. A fixed two-fold routing policy provides out-of-fold training graphs and is retained at evaluation. The graph predictor remains graph-supervised. The primary task evaluation contains 471 pairs/300 sources, while the partial/full diagnostic contains 208 claims/130 sources. These are distinct from the original fixed-consumer graph-swap cohort. Claims and evidence views remain supplied.
\par

\begin{table}[!htbp]
\centering
\caption{Consumers trained on predicted graphs, evaluated on the primary diagnostic (208 claims/130 sources). Accuracy is source-macro. Joint columns score freely generated pairs (\%). The label effect is forced-full minus forced-partial conditional second-state accuracy (percentage points), with target evidence, graph residual and remaining prefix fixed. Brackets are 95\% source-bootstrap intervals. Each model uses its reference checkpoint.}
\label{tab:revision-predicted-consumers}
\begin{tabular}{lccc}
\toprule
Model & Original-pair Joint & Partial-diagonal Joint & Label effect \\
\midrule
Qwen & 80.00 & 0.38 & $+18.85\ [13.59,24.62]$ \\
Llama & 73.72 & 0.00 & $+17.31\ [11.67,23.21]$ \\
\bottomrule
\end{tabular}\par
\end{table}

\par
Partial-diagonal first-position accuracy is already low: 30.00\% for Qwen and 21.92\% for Llama, falling to 0.38\% and 2.44\% at the second position. Replay agreement is 99.62\% and 99.23\%, respectively, and all sham checks pass. Both positions contribute to preservation failure. The fixed-prefix interventions identify a causal label effect in both families.
\par

\par
At residual scale one, zeroing the graph residual on the primary task evaluation lowers Qwen A/P/M by 43.75/44.44/30.00 percentage points and Llama A/P by 34.33/37.59 points. The corresponding 97.5\% source intervals exclude zero. Residual removal establishes graph-pathway use in native prediction. The fixed-prefix interventions identify causal label effects in the same trained consumers.
\par

\FloatBarrier
\Needspace{7\baselineskip}
\section{\texorpdfstring{Scope of the findings}{Scope of the findings}}
\label{app:limitations}
\par
The experiments establish source-update utility, decodable correct-state information and causal label influence through complementary controls. The diagnostic recurs across ten checkpoints spanning Qwen-8B, Llama-8B, Qwen-14B and an NF4 30B-A3B MoE, and in separately trained NoGraph models. Qwen and Llama consumers trained on predicted graphs retain graph-pathway use and causal label sensitivity. Synthetic nine-state training covers all 81 transitions and extends label effects to simultaneous support and opposition. Shared and Masked isolate label visibility within matched paired-format training without adding partial-preservation examples.

These complementary tests establish propagation utility and controllable readout dependence under the evaluated interfaces. The evaluation supplies claims and evidence views, with graph-supervised predictors for the learned-graph conditions. Appendices~\ref{app:test-provenance}--\ref{app:protocol} specify source splits, development cohorts, model coverage and statistical units. The results distinguish conditional interventions from free-generation accuracy and report preservation gains together with original-task and runtime costs. Matched paired-format training isolates label visibility, while factorization evaluates a broader interface change. Application examples motivate structured reporting; the empirical findings concern the benchmark interventions.
\par
\FloatBarrier
\Needspace{7\baselineskip}
\section{Complete result matrices and behavior summary}
\label{app:full-results}
The complete main matrix retains every registered condition, including unfavorable results and untrained raw-base references; scores do not determine inclusion. Follow-up configuration selection is disclosed in Appendix~\ref{app:test-provenance}. Bold marks the highest unrounded A/P/M among trained conditions in each model/dataset block, including exact ties; diagnostic columns are not ranked. Diagnostic, intervention, and robustness tables use no numerical bolding. Tables~\ref{tab:endpoint-factorization-controls}--\ref{tab:endpoint-prefix-controls} in Appendix~\ref{app:factorization} retain the complete endpoint decoding and forced-prefix controls.
\begingroup
\setlength{\tabcolsep}{4pt}
\setlength{\LTcapwidth}{\linewidth}
\begin{longtable}{llrrrrrr}
\caption{Complete Qwen matrix (30 rows), source-macro percentages. Raw Base is untrained; remaining rows use CE. M-NC: multihop NoChange; Invalid: malformed-pair count.}\label{tab:full-qwen}\\
\toprule
Data & Condition & $R$ & $A$ & $P$ & $M$ & M-NC & Invalid \\
\midrule
\endfirsthead
\toprule
Data & Condition & $R$ & $A$ & $P$ & $M$ & M-NC & Invalid \\
\midrule
\endhead
\midrule
\multicolumn{8}{r}{\emph{Continued on next page}}\\
\endfoot
\bottomrule
\endlastfoot
EB & Raw Base & 0 & 0.00 & 0.00 & 0.00 & 96.97 & 88 \\
EB & NoGraph & 0 & 92.47 & 98.43 & 66.67 & 30.30 & 0 \\
EB & All-evidence res. & 2 & 93.28 & 98.72 & 63.64 & 36.36 & 0 \\
EB & Shuffled & 2 & 93.28 & 98.01 & 69.70 & 27.27 & 0 \\
EB & Random & 2 & 95.16 & 99.78 & 45.45 & 51.52 & 0 \\
EB & Similarity & 2 & 94.89 & 99.85 & 42.42 & 54.55 & 0 \\
EB & True & 2 & 97.58 & 99.78 & 72.73 & 27.27 & 0 \\
EB & True & 3 & \textbf{99.73} & 99.98 & \textbf{96.97} & 3.03 & 0 \\
EB & True & 4 & \textbf{99.73} & \textbf{100.00} & \textbf{96.97} & 3.03 & 0 \\
EB & True & 5 & \textbf{99.73} & \textbf{100.00} & \textbf{96.97} & 3.03 & 0 \\
\midrule
FLD & Raw Base & 0 & 0.00 & 35.55 & 0.00 & 98.98 & 35 \\
FLD & NoGraph & 0 & 92.03 & 94.55 & 89.80 & 7.65 & 0 \\
FLD & All-evidence res. & 2 & 88.35 & 96.26 & 78.57 & 20.41 & 0 \\
FLD & Shuffled & 2 & 88.49 & 94.82 & 78.57 & 16.84 & 0 \\
FLD & Random & 2 & 90.23 & 97.47 & 70.92 & 22.45 & 0 \\
FLD & Similarity & 2 & 90.70 & 97.76 & 69.90 & 25.00 & 0 \\
FLD & True & 2 & 92.84 & 98.73 & 83.16 & 12.24 & 0 \\
FLD & True & 3 & 94.51 & 98.25 & 90.31 & 6.12 & 0 \\
FLD & True & 4 & \textbf{96.45} & \textbf{98.93} & \textbf{95.41} & 3.06 & 0 \\
FLD & True & 5 & 96.32 & 98.42 & 94.90 & 1.02 & 0 \\
\midrule
SciFact & Raw Base & 0 & 0.00 & 45.45 & N/A & N/A & 0 \\
SciFact & NoGraph & 0 & 42.74 & 18.18 & N/A & N/A & 0 \\
SciFact & All-evidence res. & 2 & 37.71 & 18.18 & N/A & N/A & 0 \\
SciFact & Shuffled & 2 & 39.11 & 27.27 & N/A & N/A & 0 \\
SciFact & Random & 2 & 68.44 & 90.91 & N/A & N/A & 0 \\
SciFact & Similarity & 2 & 69.55 & \textbf{100.00} & N/A & N/A & 0 \\
SciFact & True & 2 & \textbf{71.23} & \textbf{100.00} & N/A & N/A & 0 \\
SciFact & True & 3 & 68.44 & \textbf{100.00} & N/A & N/A & 0 \\
SciFact & True & 4 & 70.39 & \textbf{100.00} & N/A & N/A & 0 \\
SciFact & True & 5 & 70.67 & 90.91 & N/A & N/A & 0 \\
\end{longtable}
\endgroup

\Needspace{7\baselineskip}
\begingroup
\setlength{\tabcolsep}{4pt}
\setlength{\LTcapwidth}{\linewidth}
\begin{longtable}{llrrrrrr}
\caption{Complete Llama matrix (30 rows), source-macro percentages. Raw Base is untrained; remaining rows use CE. M-NC: multihop NoChange; Invalid: malformed-pair count.}\label{tab:full-llama}\\
\toprule
Data & Condition & $R$ & $A$ & $P$ & $M$ & M-NC & Invalid \\
\midrule
\endfirsthead
\toprule
Data & Condition & $R$ & $A$ & $P$ & $M$ & M-NC & Invalid \\
\midrule
\endhead
\midrule
\multicolumn{8}{r}{\emph{Continued on next page}}\\
\endfoot
\bottomrule
\endlastfoot
EB & Raw Base & 0 & 0.00 & 0.00 & 0.00 & 0.00 & 374 \\
EB & NoGraph & 0 & 93.82 & 98.55 & 78.79 & 21.21 & 0 \\
EB & All-evidence res. & 2 & 91.40 & 98.27 & 63.64 & 36.36 & 0 \\
EB & Shuffled & 2 & 93.82 & 98.06 & 78.79 & 21.21 & 0 \\
EB & Random & 2 & 94.62 & 99.88 & 39.39 & 60.61 & 0 \\
EB & Similarity & 2 & 94.62 & 99.85 & 39.39 & 60.61 & 0 \\
EB & True & 2 & 98.66 & 99.78 & 84.85 & 15.15 & 0 \\
EB & True & 3 & \textbf{99.73} & 99.94 & \textbf{96.97} & 3.03 & 0 \\
EB & True & 4 & \textbf{99.73} & \textbf{99.97} & \textbf{96.97} & 3.03 & 0 \\
EB & True & 5 & \textbf{99.73} & \textbf{99.97} & \textbf{96.97} & 3.03 & 0 \\
\midrule
FLD & Raw Base & 0 & 0.00 & 0.00 & 0.00 & 0.00 & 629 \\
FLD & NoGraph & 0 & 90.03 & 95.18 & 82.65 & 17.35 & 0 \\
FLD & All-evidence res. & 2 & 90.56 & 94.40 & 86.22 & 11.73 & 0 \\
FLD & Shuffled & 2 & 86.41 & 96.22 & 76.53 & 22.45 & 0 \\
FLD & Random & 2 & 88.76 & 98.24 & 65.31 & 26.02 & 0 \\
FLD & Similarity & 2 & 87.15 & 97.72 & 62.24 & 29.08 & 0 \\
FLD & True & 2 & 91.90 & 98.62 & 71.94 & 25.00 & 0 \\
FLD & True & 3 & 93.44 & 98.31 & 84.69 & 13.78 & 0 \\
FLD & True & 4 & 94.51 & 98.66 & 91.84 & 5.61 & 0 \\
FLD & True & 5 & \textbf{96.39} & \textbf{99.20} & \textbf{94.90} & 3.57 & 0 \\
\midrule
SciFact & Raw Base & 0 & 0.00 & 0.00 & N/A & N/A & 179 \\
SciFact & NoGraph & 0 & 38.27 & 31.82 & N/A & N/A & 0 \\
SciFact & All-evidence res. & 2 & 34.92 & 13.64 & N/A & N/A & 0 \\
SciFact & Shuffled & 2 & 38.27 & 18.18 & N/A & N/A & 0 \\
SciFact & Random & 2 & 65.92 & 81.82 & N/A & N/A & 0 \\
SciFact & Similarity & 2 & 65.08 & 81.82 & N/A & N/A & 0 \\
SciFact & True & 2 & 65.92 & 81.82 & N/A & N/A & 0 \\
SciFact & True & 3 & \textbf{66.48} & 81.82 & N/A & N/A & 0 \\
SciFact & True & 4 & 65.27 & \textbf{90.91} & N/A & N/A & 0 \\
SciFact & True & 5 & 65.64 & 72.73 & N/A & N/A & 0 \\
\end{longtable}
\endgroup

\FloatBarrier
\begin{minipage}{\linewidth}
\subsection{Behavior summary}
\label{app:behavior}
All CE predictions in the main paired-task matrix parse successfully. A-DeltaMatch (equal to A-Joint here), A-NoChange, and A-WrongChange sum to 100\%, as do P-StayRate and P-SpuriousChange. StayRate includes unchanged wrong states; malformed raw-base outputs do not count as preservation.
\begin{table}[H]
\centering
\caption{True ($R=2$) minus NoGraph ($R=0$), source-macro behavior changes (pp). DM: DeltaMatch; NC: NoChange; WC: WrongChange; Stay: StayRate; Spur: SpuriousChange. Arrows indicate preferred directions.}
\label{tab:behavior-summary}
\setlength{\tabcolsep}{5pt}
\begin{tabular}{@{}lrrrrr@{}}
\toprule
Dataset & A-DM $\uparrow$ & A-NC $\downarrow$ & A-WC $\downarrow$ & P-Stay $\uparrow$ & P-Spur $\downarrow$ \\
\midrule
\multicolumn{6}{l}{\textit{Qwen3-8B-Base}} \\
EntailmentBank & +5.11 & -4.84 & -0.27 & +1.35 & -1.35 \\
FLDx2-formal & +0.80 & -2.07 & +1.27 & +2.55 & -2.55 \\
SciFact & +28.49 & -0.56 & -27.93 & +81.82 & -81.82 \\
\midrule
\multicolumn{6}{l}{\textit{Llama-3.1-8B}} \\
EntailmentBank & +4.84 & -4.84 & 0.00 & +1.23 & -1.23 \\
FLDx2-formal & +1.87 & -2.14 & +0.27 & +2.00 & -2.00 \\
SciFact & +27.65 & -3.35 & -24.30 & +59.09 & -59.09 \\
\bottomrule
\end{tabular}
\end{table}

\end{minipage}
\FloatBarrier

\end{document}